\documentclass[10pt,journal,compsoc]{IEEEtran}
\usepackage{subfigure}
\usepackage{graphicx}
\usepackage{caption} 
\usepackage{amsfonts,amssymb, amsthm, amsmath}
\usepackage{rotating}
\usepackage{multirow, multicol}
\usepackage{makecell}
\usepackage{diagbox}
\usepackage{soul}
\usepackage[linesnumbered,ruled, vlined]{algorithm2e}
\usepackage{algpseudocode}
\usepackage{arydshln} 
\usepackage[usenames,dvipsnames]{xcolor} 
\usepackage[capitalize]{cleveref}
\usepackage[capitalize]{cleveref}
\usepackage[normalem]{ulem}
\useunder{\uline}{\ul}{}

\crefname{section}{Sec.}{Secs.}
\Crefname{section}{Section}{Sections}
\Crefname{table}{Table}{Tables}
\crefname{table}{Tab.}{Tabs.}

\usepackage{booktabs}
\usepackage{multirow}
\usepackage[normalem]{ulem}
\useunder{\uline}{\ul}{}

\ifCLASSOPTIONcompsoc
\usepackage[nocompress]{cite}
\else
\usepackage{cite}
\fi
\ifCLASSINFOpdf
\else
\fi

\begin{document}
		%
		\title{Information-Shared Transformer for \\ Efficient Image Super-Resolution}
		%
		%
		%
		%
		
		\author{Hesong Li, Ying Fu,~\IEEEmembership{Senior Member, IEEE}, Debin Zhang, Xin Yuan,~\IEEEmembership{Senior Member, IEEE}, Yong Guo, and Yulun Zhang
			\IEEEcompsocitemizethanks{
				\IEEEcompsocthanksitem Hesong Li and Ying Fu are with School of Computer Science and Technology, Beijing Institute of Technology, Beijing, China. Email: lihesong2@bit.edu.cn, fuying@bit.edu.cn. \protect\\
            \vspace{-8pt}
            \IEEEcompsocthanksitem Debing Zhang is with Xiaohongshu Inc., Beijing, China. Email: debingzhangchina@gmail.com. \protect\\
            \vspace{-8pt}
            \IEEEcompsocthanksitem Xin Yuan is with Westlake University, Hangzhou, China. Email: xyuan@westlake.edu.cn. \protect\\
            \vspace{-8pt}
            \IEEEcompsocthanksitem Yong Guo is with Max Planck Institute for Informatics, Saarbrücken, Germany. Email: guoyongcs@gmail.com. \protect\\
            \vspace{-8pt}
            \IEEEcompsocthanksitem Yulun Zhang is with MoE Key Lab of Artificial Intelligence, AI Institute, Shanghai Jiao Tong University, Shanghai, China. Email: yulun100@gmail.com. \protect\\
			}
		}
		
		%
		%

 \markboth{IEEE TRANSACTIONS ON PATTERN ANALYSIS AND MACHINE INTELLIGENCE }%
{Fu \MakeLowercase{\textit{et al.}}: Coded Hyperspectral Image Reconstruction using Deep External and Internal Learning}
	\IEEEtitleabstractindextext{%
		\begin{abstract}
			Single-image super-resolution (SR) aims to reconstruct high-resolution details from a low-resolution image. Transformer-based methods have achieved great success on SR by using self-attention operations, but the high computational complexity of the self-attention mechanism hinders their application, especially for lightweight models and high-speed applications. In this paper, we propose an efficient SR Transformer architecture, named information-shared Transformer, by increasing feature diversity and sharing channel and spatial information. Firstly, we design a channel-shared gate to enhance the efficiency of feature conversion between self-attention operations. It represents the required nonlinear mapping efficiently via a symmetric double-branch gate structure and channel information sharing. Secondly, we propose spatial-shared embedding to enhance the efficiency of feature embedding for self-attention operations. It embeds patches of different sizes into a token in different self-attention heads, thereby learning multi-scale long-distance dependencies in the image and reducing the computational complexity of self-attention operations by reducing tokens. Experimental results show that with the proposed designs, our information-shared Transformer outperforms state-of-the-art SR methods in different model sizes with higher efficiency. The code and pretrained models will be accessible.
		\end{abstract}
		
		}

	\maketitle

	\IEEEdisplaynontitleabstractindextext

	%
	\IEEEpeerreviewmaketitle
	
	\IEEEraisesectionheading{
		\section{Introduction}
		\label{sec:intro}
	}

\IEEEPARstart{S}{ingle}-image super-resolution (SR), an essential task in the field of low-level computer vision, aims to reconstruct high-resolution (HR) images from corresponding low-resolution (LR) inputs. It has wide applications across diverse domains such as biomedicine \cite{micro}, object recognition \cite{recognition}, and point-scanning microscopy \cite{imaging}, where the enhancement of image resolution can significantly improve the quality of information extracted. 

Recent advances in deep learning, especially convolutional neural networks (CNNs) \cite{SRCNN, SRGAN, EDSR}, have substantially improved SR methods, largely due to their proficiency in extracting high-frequency features from low-resolution images. Contemporary approaches incorporate attention mechanisms \cite{RCAN, RFDN, BSRN, SAN} to facilitate complex non-linear mapping required in the reconstruction process. Additionally, innovative convolution structures \cite{DWC,BSRN,MSC} are developed to augment the efficiency of CNNs.

\begin{figure}
    \centering
    \includegraphics[width=.9\linewidth]{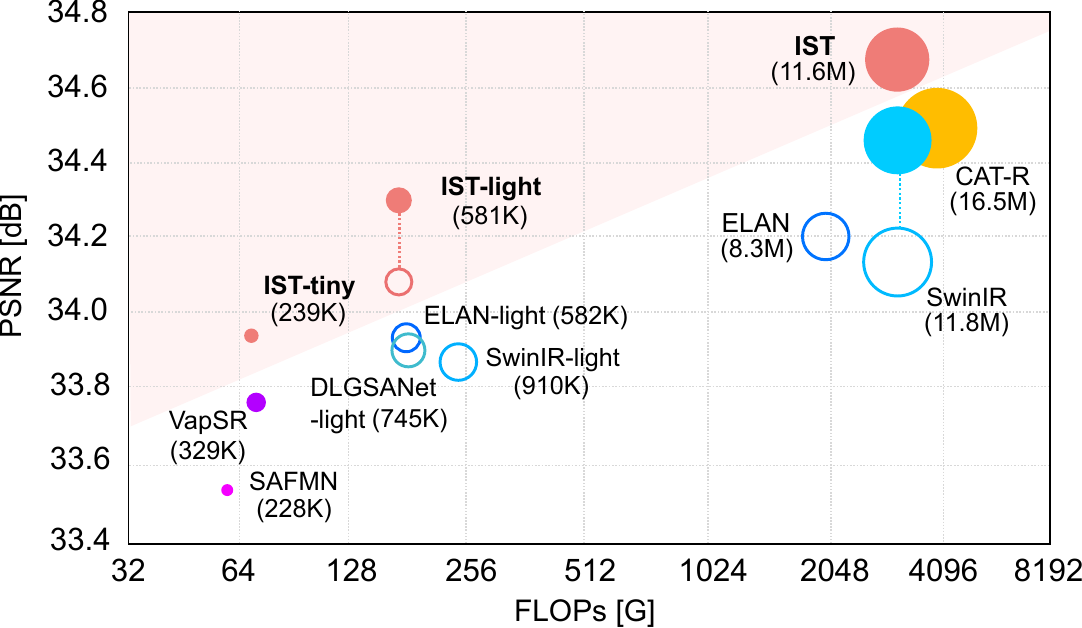}
    \vspace{-2mm}
    \caption{Performance and model complexity comparison on Set14 \cite{Set14} benchmark for $\times$2 super-resolution. The circle radius indicates the model size. Our information-shared Transformer models trained on DIV2K \cite{DIV2K} (hollow circle) and DF2K \cite{DIV2K, F2K} (solid circle) outperform the state-of-the-art efficient SR methods (\emph{i.e.}, SAFMN \cite{SAFMN}, VapSR \cite{VapSR}, SwinIR-light \cite{SwinIR}, ELAN-light \cite{ELAN}, and DLGSANet-light \cite{DLGSANet}) and classic SR methods (\emph{i.e.}, SwinIR \cite{SwinIR}, ELAN \cite{ELAN}, and CAT-R \cite{CAT-R}). }
    \label{fig:line}
    \vspace{-5mm}
\end{figure}

CNNs primarily capture local features, whereas distant, similar textures also provide useful cues for restoring high-frequency details. In an effort to exploit the self-similarity of distant pixels, recent studies, drawing inspiration from Transformers in natural language processing \cite{attention}, have introduced self-attention mechanisms in SR networks \cite{TTSR}. Despite their remarkable success, the high computational complexity of the self-attention mechanism hinders the practical application of Transformers, especially in lightweight networks and high-speed applications. Some studies have explored the use of different window mechanisms \cite{SwinIR,ELAN,CAT-R,DLGSANet,SPIN} to reduce the computational complexity of self-attention, in order to design more efficient Transformers.

With its ability to model long-range dependencies, the Transformer has become the fundamental paradigm for classical super-resolution tasks. However, there are still two issues to be addressed for the efficiency of SR Transformers: 1) Previous SR Transformers use simple connection modules between adjacent self-attention operations and use the same token embedding method in different self-attention heads. The attention maps and the features in adjacent blocks and different heads tend to be similar \cite{dis-reg, slim}, which limits the ability of Transformers to extract diverse features. 2) The structure of the Transformer has redundancy, which may result in unnecessary computational complexity. 

In this paper, we design an information-shared Transformer for efficient SR, which achieves superior efficiency via channel and spatial information sharing in each information-shared Transformer block. The information-sharing mechanisms increase the diversity of features in different self-attention operations and reduce costs at the same time. Our design addresses limited feature diversity and redundant computation in efficient SR Transformers.

Specifically, our information-shared Transformer enhances the efficiency of feature conversion between self-attention operations through a channel-shared gate, and enhances the efficiency of feature embedding in self-attention operations via spatial-shared embedding. For feature conversion, our channel-shared gate introduces a symmetric gate structure to pay attention to different spatial information in both branches. We split feature extraction into channel and spatial parts, and make the two spatial feature extraction branches with large convolution kernels share the same channel feature extractor. Thus, the channel-shared gate can learn consistent spatial information in each channel, and the computational cost of channel feature extraction is reduced. For feature embedding, our spatial-shared embedding converts feature patches of varying sizes into a single token in different self-attention heads. This strategy increases the diversity of information encoding, thereby facilitating the learning of multi-scale correlation in images. At the same time, it reduces the number of tokens by sharing the same embedded token across different spatial positions and reduces the computational complexity of self-attention operations. Experimental results show that with the proposed channel-shared gate and spatial-shared embedding, our information-shared Transformer models outperform state-of-the-art methods in efficient SR and classic SR across various model sizes, as shown in Fig.~\ref{fig:line}. 

In summary, the main contributions are that we
\begin{itemize}
\item present a channel-shared gate, which can provide appropriate and efficient feature conversion between self-attention layers;
\item propose a spatial-shared embedding, which can develop multi-scale patch correlation in images and reduce the cost of self-attention operations;
\item design information-shared Transformer models in three sizes, which outperform existing SR methods with higher efficiency.
\end{itemize}

The remainder of this paper is organized as follows. In Section \ref{sec:RW}, we review related SR methods, including both CNN-based methods and Transformer-based methods. Section  \ref{sec:IST} introduces our information-shared Transformer for efficient SR. Both quantitative and qualitative experimental analyses of our method are provided in Section \ref{sec:exp}. Conclusions and future directions are presented in Section \ref{sec:conc}.

\section{Related Work}\label{sec:RW}
In this section, we briefly review the CNN-based and Transformer-based SR methods.

\vspace{5pt}\noindent\textbf{CNN-based SR methods.} Deep learning technology has been widely applied in the field of image processing \cite{he1,he2,gong1,gong2,chen2,gao1,gao2,zhang1,SFIN,SFFN,BinRVR}. The early SRCNN \cite{SRCNN} establishes CNNs for SR and shows the potential of deep learning. Subsequent work refines CNN architectures to improve feature extraction, with attention mechanisms helping networks focus on salient details. For example, RCAN \cite{RCAN} uses channel attention to emphasize informative, high-frequency features, and pixel attention \cite{PA} assigns weights across both channels and spatial positions to enhance details more finely. On the convolution side, efficient designs such as depth-wise separable \cite{DWC}, blueprint \cite{BSRN}, multi-scale \cite{MSC}, and shift convolutions \cite{ShiftConv} reduce computation while preserving or improving feature quality. VapSR \cite{VapSR} combines large-kernel convolutions with attention to expand the receptive field and competes with lightweight SR methods evaluated in NTIRE 2022 \cite{NTIRE}. SAFMN \cite{SAFMN} learns multi-scale features with independent branches and aggregates them for spatially adaptive modulation. EMSR \cite{EMSR} inserts Low-Rank Adaptation for Convolutions (ConvLoRA) into the Super-Resolution architecture, adapting pre-trained convolutional layers with low-rank updates while retaining efficient inference.

Besides structural design, knowledge distillation and lookup tables also support efficient models. DIPNet \cite{DIPNet} proposes efficient multi-anchor distillation and iterative network pruning. LightBSR \cite{LightBSR} is a lightweight blind SR model that makes Implicit Degradation Representation more discriminative via distillation: a degradation-prior–guided contrastive teacher and feature alignment to transfer degradation knowledge to a student for efficient inference. AutoLUT \cite{AutoLUT} introduces learned, flexible lookup table (LUT) sampling and adaptive residual links to better exploit pixel information and reconstruct fine details in LUT-based super-resolution with minimal cost.

Despite these advances in local feature extraction, most CNN-based SR methods still struggle to capture global dependencies.

\begin{figure*}[h]
    \centering
    \includegraphics[width=.9\linewidth]{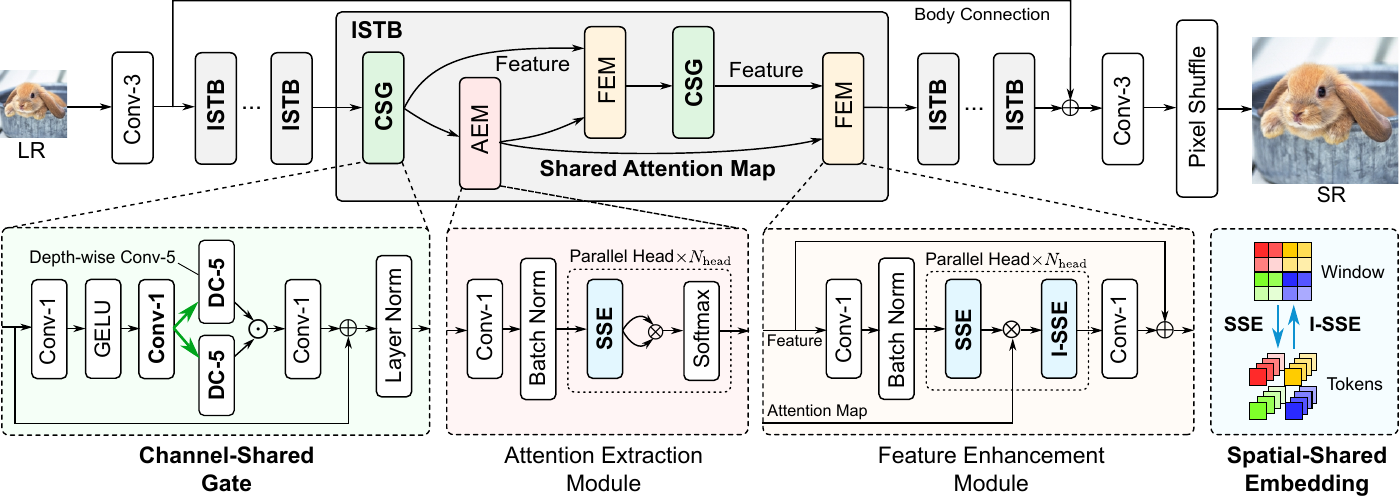}
    \vspace{-2mm}
    \caption{Illustration of the proposed information-shared Transformer with Information-Shared Transformer Blocks (ISTBs). In each ISTB, the proposed channel-shared gate is used to convert features efficiently between self-attention operations in the attention extraction module and feature enhancement module, and the proposed spatial-shared embedding is used in the self-attention operations to embed different features from multi-scale patches and windows in different self-attention heads. The comparison of our channel-shared gate and existing convolution modules is shown in Fig.~\ref{fig:CSG}. The process of our spatial-shared embedding and the comparison with the previous embedding method are shown in Fig.~\ref{fig:SSE}.}
    \vspace{-2mm}
    \label{fig:frame}
\end{figure*}

\vspace{5pt}\noindent\textbf{Transformer-based SR methods.} Transformers, first successful in natural language processing \cite{attention}, are adapted to SR due to their self-attention, which captures long-range dependencies. TTSR \cite{TTSR} leverages image self-similarity for SR. However, self-attention has quadratic cost with respect to the number of tokens. Swin Transformer \cite{SwinT} and SwinIR \cite{SwinIR} reduce cost by limiting attention to local windows. CAT-R \cite{CAT-R} processes horizontal and vertical rectangular windows in parallel to broaden attention and integrate distant features. ELAN \cite{ELAN} adds multi-scale windows, a lightweight shift convolution between attention layers, and reuses attention maps across blocks to further cut cost. DLGSANet \cite{DLGSANet} designs a simple multi-head dynamic local self-attention for efficient local feature extraction. SPIN \cite{SPIN} groups similar pixels into superpixels for interpretable regions and applies attention within them. 

More recently, vision Transformers incorporate new technologies such as diffusion models to further enhance the effectiveness of feature enhancement. PiSA-SR \cite{PiSA-SR} is a pixel-level and semantic-level adjustable super-resolution method that learns two LoRA modules on top of a pretrained Stable Diffusion (SD) model to achieve superior and controllable super-resolution results. AdcSR \cite{AdcSR} compresses one-step diffusion SR (OSEDiff) into a diffusion-GAN via Adversarial Diffusion Compression, pruning/distilling modules to achieve up to 9.3× faster inference with competitive quality. SparseViT \cite{SparseViT} replaces dense attention with sparse self-attention in a vision Transformer, stably capturing non-semantic artifacts for image forgery detection while cutting computation. SFHformer \cite{SFHformer} incorporates the Fast Fourier Transform (FFT) into the Transformer to comprehensively process spatial-domain and frequency-domain information. TransMamba \cite{TransMamba} combines the spectral-banded Transformer with the Mamba structure to capture long-range dependencies.

Although Transformers have improved their performance through long-term development, their enormous computational complexity increases the difficulty of practical application. We give new ideas to increase Transformer’s efficiency by sharing channel and spatial information in converting and embedding features.

\section{Information-Shared Transformer}\label{sec:IST}
In this section, we first formulate the problem of single-image super-resolution (SR) and describe our motivation for introducing information sharing in our information-shared Transformer for efficient SR. Then, we show the macrostructure of our information-shared Transformer block, which is the key component of our information-shared Transformer and includes attention-map sharing, channel-information sharing, and spatial-information sharing. Finally, the proposed channel-shared gate for channel-information sharing and the spatial-shared embedding for spatial-information sharing are described in detail, respectively.

\subsection{Formulation and Motivation}
The SR task aims to reconstruct high-frequency details from a low-resolution input image $\boldsymbol{I}_\text{LR}$ and obtain a higher-resolution counterpart $\boldsymbol{I}_\text{SR}$. Our information-shared Transformer learns the mapping relationship between $\boldsymbol{I}_\text{LR}$ and the corresponding high-resolution label $\boldsymbol{I}_\text{HR}$ from training datasets, thereby predicting the high-resolution image $\boldsymbol{I}_\text{SR}$. As shown in Fig.~\ref{fig:frame}, the information-shared Transformer first uses a convolution to extract features from the input image $\boldsymbol{I}_\text{LR}$, then uses multiple information-shared Transformer blocks with the same structure to gradually enhance the extracted features. Finally, it uses a convolution and a pixel-shuffle operation to reconstruct the enhanced features into the high-resolution output image $\boldsymbol{I}_\text{SR}$. A skip connection is connected to the two ends of the stacked information-shared Transformer blocks for easy training.

With the progressive feature enhancement structure, the efficiency of the whole network is determined by the efficiency of each information-shared Transformer block. As a Transformer block, our information-shared Transformer block consists of self-attention operations and connection modules between the self-attention operations. The self-attention operations in Transformers are mainly composed of two matrix multiplications. The first one is used to compute the attention map, which represents the long-distance relationship between different spatial positions in the input image or feature maps. The second one is used to enhance features according to the obtained attention map. The connection modules are used to convert features for attention operations and enhance local features, which are mainly achieved through efficient convolution structures.

From the aforementioned composition of Transformer blocks, there are two ways to enhance the efficiency of the information-shared Transformer block. The first way is to use more efficient connection modules to provide the most suitable feature conversions between self-attention operations, thereby reducing the burden on the self-attention operations. The second way is to enhance the efficiency of self-attention operations themselves. Inspired by the recent efficient Transformer ELAN \cite{ELAN}, which reuses attention maps in different blocks to reduce the cost of computing the attention maps, we use channel and spatial-information sharing to reduce costs in the connection modules and the self-attention operations, respectively, and increase the feature diversity in them to ensure their performances. 

Firstly, we present a channel-shared gate as a connection module to enhance the efficiency of feature conversion between self-attention operations. It increases the feature-conversion diversity and reduces cost by using a symmetric double-branch gate structure and sharing the same channel-feature extractor in the two branches. Secondly, we present a spatial-shared embedding to enhance the efficiency of self-attention operations. The computational cost of the two matrix multiplications in self-attention operations is proportional to the quadratic power of the token number embedded in a window. Our spatial-shared embedding method embeds multiple pixels in a patch into a single token to reduce the token number, and uses different settings of window and patch sizes in different self-attention heads to increase feature embedding diversity. With the attention-map sharing, the channel-shared gate, and the spatial-shared embedding in the information-shared Transformer blocks, our information-shared Transformer can enhance different types of features efficiently. 

\subsection{Information-Shared Transformer Block}

We propose a novel Transformer-based block, named information-shared Transformer block, to enhance deep features gradually and efficiently with attention map sharing, channel information sharing, and spatial information sharing mechanisms. For the channel and spatial information sharing, we only introduce their position and usage in the information-shared Transformer block here, and their design is presented in Section~\ref{sec:CSG} and~\ref{sec:SSE}.

\vspace{5pt}\noindent\textbf{Attention map sharing.}
An attention map-sharing mechanism inspired by attention reusing in ELAN \cite{ELAN} is used in our information-shared Transformer block to reduce the total computational cost of computing attention maps. The self-attention operations are mainly composed of two parts. The first part is used to compute the attention map, which represents the long-distance relationship between different spatial positions in the input image or feature maps. The second part is used to enhance features according to the obtained attention map. As shown in Fig.~\ref{fig:frame}, we design an attention extraction module for the first part of the self-attention operations and design a feature enhancement module for the second part of the self-attention operations in our information-shared Transformer block. To reduce the computational cost of computing attention maps, we use one attention extraction module in each information-shared Transformer block and use two feature enhancement modules sharing the same attention map obtained by the attention extraction module. Therefore, each information-shared Transformer block computes the attention map once and enhances features twice.

\vspace{5pt}\noindent\textbf{Channel information sharing.}
As shown in Fig.~\ref{fig:frame}, our channel-shared gates with channel-information sharing are used in the information-shared Transformer block twice to convert features before the self-attention operations. The first channel-shared gate is in the front of the information-shared Transformer block. It provides appropriate feature conversion between different information-shared Transformer blocks to make them focus on different types of features and long-range dependencies. The results of this channel-shared gate have effects on both the attention extraction module and the two feature enhancement modules. The second channel-shared gate is between the two feature enhancement modules. It provides appropriate feature conversion between the two feature enhancement modules to make them focus on different types of features. The results of this channel-shared gate only have effects on the second feature enhancement module. Channel information-sharing mechanism is used in the channel-shared gate to increase the feature-conversion diversity and reduce the cost of channel feature extraction. It will be described in detail in Section~\ref{sec:CSG}.

\begin{figure*}[h]
    \centering
    \includegraphics[width=\linewidth]{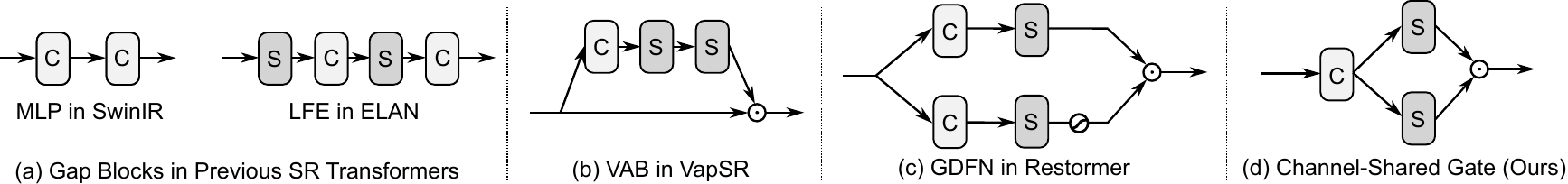}
    \caption{Comparison of different convolutional modules with channel (marked as ``C'') and spatial (marked as ``S'') processes. The comparison modules include multilayer perceptron (MLP) in SwinIR \cite{SwinIR}, local feature extractor (LFE) in ELAN \cite{ELAN}, vast-receptive-field attention block (VAB) in VapSR \cite{VapSR}, and gated-Dconv feed-forward network (GDFN) in Restormer \cite{Restormer}. Other details like activation functions and skip connections are omitted. Their performances as connection modules in Transformers are shown in Table~\ref{tab:connection}. Our channel-shared gate with symmetric double-branch gate structure and channel-information sharing can convert complex non-linear features efficiently between self-attention operations.}
    \label{fig:CSG}
\end{figure*}

\vspace{5pt}\noindent\textbf{Spatial information sharing.}
As shown in Fig.~\ref{fig:frame}, our spatial-shared embedding with spatial-information sharing is used in the attention extraction module and the two feature enhancement modules to embed features into tokens for the self-attention operations. 

In each attention extraction module, the input feature maps are projected into hidden spaces by a 1$\times$1 convolution, and divided into different self-attention heads for extracting different types of attention and long-range dependencies. Batch normalization is used to normalize features after the 1$\times$1 convolution. Then, our spatial-shared embedding embeds the projected features into tokens. To reduce cost, the query and key in the $i$-th self-attention head are set to the same matrix $\boldsymbol{Q}_i$, which is projected into the same latent space by the 1$\times$1 convolution. The attention map $\boldsymbol{A}_i$ in the $i$-th self-attention head is calculated using shared query and key features \cite{NLRN, ELAN},
\begin{equation}
    \boldsymbol{A}_i=\text{Softmax}(\boldsymbol{Q}_i\boldsymbol{Q}_i^\text{T}).\label{eq:A}
\end{equation}
The attention map $\boldsymbol{A}_i$ is temporarily saved and will be reused in the $i$-th self-attention head of the following two feature enhancement modules.

In each feature enhancement module, the input feature maps are projected into hidden spaces by a 1$\times$1 convolution, and divided into different self-attention heads for enhancing different types of features. After the 1$\times$1 convolution and batch normalization, our spatial-shared embedding embeds the projected features into tokens as the value $\boldsymbol{V}_i$ of self-attention. Then, $\boldsymbol{V}_i$ is weighted according to the corresponding saved attention map $\boldsymbol{A}_i$,
\begin{equation}
    \boldsymbol{V'}_i=\boldsymbol{A}_i\boldsymbol{V}_i^\text{T}.\label{eq:V}
\end{equation}
In the two feature enhancement modules, $\boldsymbol{V}_i$ is different, but $\boldsymbol{A}_i$ is the same matrix from the attention extraction module. Finally, an inverse spatial-shared embedding is used to convert the obtained $\boldsymbol{V'}_i$ back to a whole feature map, and a 1$\times$1 convolution fuses the features from different heads. A skip connection on the feature enhancement module is also used to stabilize the training process.

A spatial information-sharing mechanism is used in our spatial-shared embedding to increase the feature-embedding diversity and reduce the cost of self-attention operations. It will be described in detail in Section~\ref{sec:SSE}.

\subsection{Channel-Shared Gate} \label{sec:CSG} 
The channel-shared gate is used to act as a connection module between self-attention operations in our information-shared Transformer block to convert feature maps. Its main difference from the existing connection modules and common convolution modules is that it uses a symmetric two-branch gate structure to realize higher-order feature conversions and increase efficiency through channel information-sharing. The structural comparison of the channel-shared gate with other convolution modules is shown in Fig.~\ref{fig:CSG}. Other details of channel-shared gate are shown in Fig.~\ref{fig:frame}.

\vspace{5pt}\noindent\textbf{Symmetric gate structure.}
As shown in Fig.~\ref{fig:CSG}(a), previous SR Transformers use multilayer perceptron \cite{SwinIR} and lightweight convolutional blocks like local feature extractor \cite{ELAN} between self-attention operations to convert feature maps. The representational capacity of these simple modules is limited and it is difficult for them to capture the complex nonlinear conversion relationship between two adjacent self-attention layers. To enhance the efficiency of feature conversion between self-attention layers, our channel-shared gate introduces a gate structure with an element-wise product, which can represent more complex nonlinear feature transformations. 

 Figs.~\ref{fig:CSG}(b) and (c) show similar structures containing element-wise products. One is the pixel attention in a CNN-based SR method VapSR \cite{VapSR} and the other is the gate structure in a general image restoration method Restormer \cite{Restormer}. These two modules restrict one of the branches to the attention and the other to the original features. Different from that, the two branches of our channel-shared gate are structured identically and neither of them is restricted, which makes it possible to focus on different spatial information in the two branches and fuse them by the product. Therefore, the proposed channel-shared gate has more freedom in feature representation and can convert more kinds of features.

\vspace{5pt}\noindent\textbf{Channel information sharing.}
As shown in Fig.~\ref{fig:CSG}(d), feature extraction in a channel-shared gate is split into channel dimension and spatial dimension utilizing a depth-separable convolutional structure to reduce the computations. For the SR task, spatial information is crucial for the recovery of high-frequency details in the image. Two large-kernel convolutions of 5$\times$5 size are used to extract the spatial features in both branches, which have a larger receptive field than the 3$\times$3 convolution in Restormer \cite{Restormer}.

To further reduce the computations, the extraction of the channel information, which is not as important as the spatial information, is merged into a single 1$\times$1 convolution in front of two branches. Compared to the gate structure of Restormer \cite{Restormer} shown in Fig.~\ref{fig:CSG}(c), in addition to reducing the computations of one convolution, channel information sharing also makes it easier for two branches to learn interrelated spatial information. The depth-wise convolutions in both branches process the spatial information of each channel independently. It is difficult to match the spatial information channel-by-channel if different channel information extractors are used in the two branches. When the two branches have the same channel feature extractor, the extracted spatial features have stronger consistency in each channel. Then the element-wise product can fuse the aligned spatial information for each channel. 

\vspace{5pt}\noindent\textbf{Processing flow.}
The processing flow of our channel-shared gate is shown in Fig.~\ref{fig:frame}. Given an input feature map $\boldsymbol{F}_\text{in}$ with $C_\text{block}$ channels, our channel-shared gate first uses a 1$\times$1 convolution $\text{Conv}_\text{in}$ to project $\boldsymbol{F}_\text{in}$ into an implicit feature space with $C_\text{CSG}$ channels,
\begin{equation}
    \boldsymbol{F}_\text{inner}=\text{Conv}_\text{in}(\boldsymbol{F}_\text{in}).
\end{equation}
A Gaussian error linear unit (GELU) \cite{GELU} followed by a 1$\times$1 convolution $\text{Conv}_\text{c}$ mixes information across channels,
\begin{equation}
    \boldsymbol{F}_\text{c}=\text{Conv}_\text{c}(\text{GELU}(\boldsymbol{F}_\text{inner})).
\end{equation}
Then, two 5$\times$5 depth-wise convolutions $\text{Conv}_\text{s1}$ and $\text{Conv}_\text{s2}$ extract spatial features in the two branches of the channel-shared gate, and an element-wise product fuses the extracted spatial features,
\begin{equation}
    \boldsymbol{F}_\text{s}=\text{Conv}_\text{s1}(\boldsymbol{F}_\text{c})
    \odot\text{Conv}_\text{s2}(\boldsymbol{F}_\text{c}),
\end{equation}
where ``$\odot$" means the element-wise product. Next, a 1$\times$1 convolution $\text{Conv}_\text{out}$ mixes channels again and projects the spatial features back to the original feature space with $C_\text{block}$ channels,
\begin{equation}
    \boldsymbol{F}_\text{outer}=\text{Conv}_\text{out}(\boldsymbol{F}_\text{s}).
\end{equation}
Finally, a skip connection and layer normalization \cite{LN} stabilize training,
\begin{equation}
    \boldsymbol{F}_\text{out}=\text{LN}(\boldsymbol{F}_\text{outer}+\boldsymbol{F}_\text{in}).
\end{equation}

Layer normalization is essential for our channel-shared gate. Removing it causes numerical overflow and NaN (not-a-number) outputs during training; it must therefore be retained when reproducing our gate. Our gate converts features twice per information-shared Transformer block for attention extraction and feature enhancement.

\begin{figure}
    \centering
    \includegraphics[width=.9\linewidth]{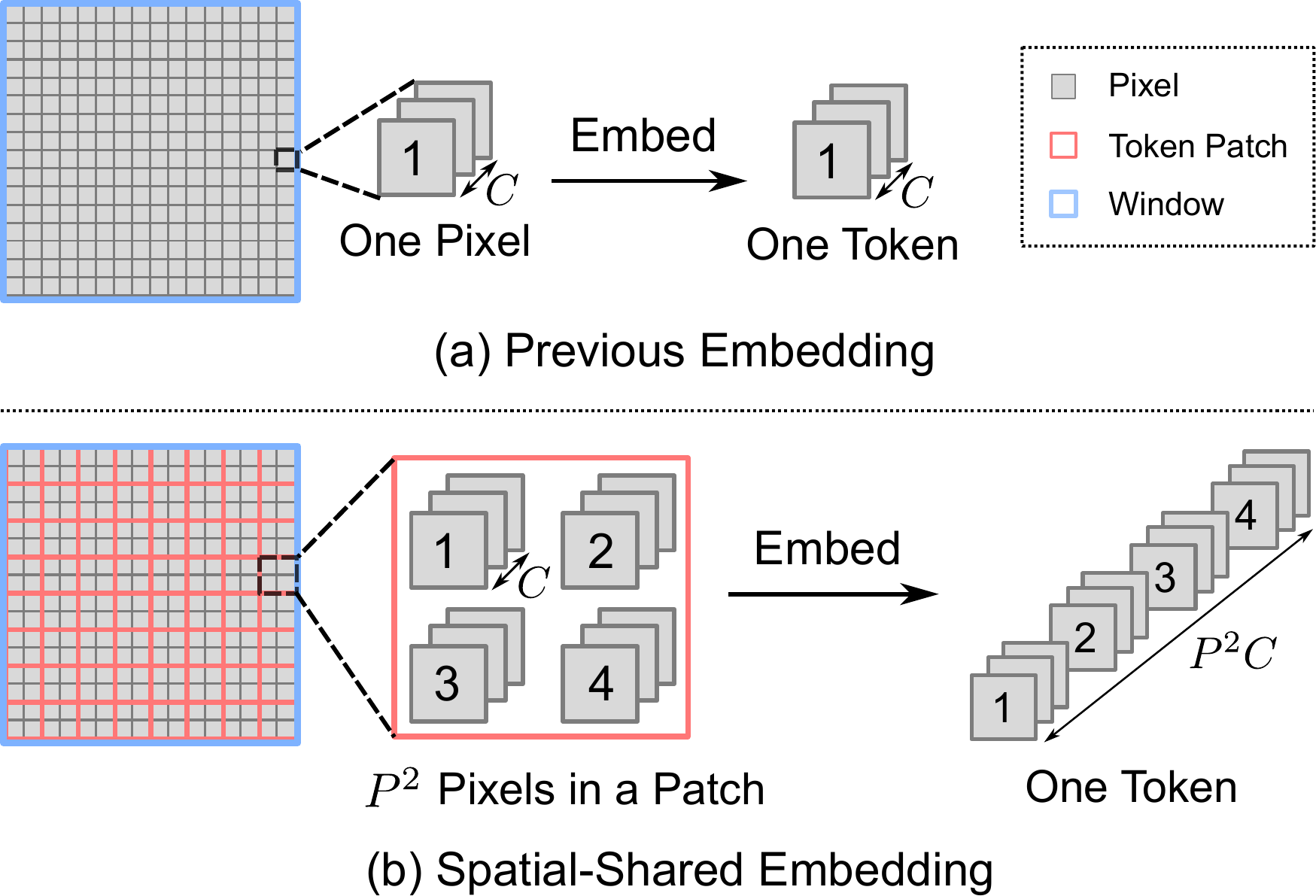}
    \caption{Comparison of the previous embedding method used in SR Transformers \cite{SwinIR, ELAN, CAT-R} and our spatial-shared embedding. $C$ is the channel number of a pixel, and $P$ is the patch size. Our spatial-shared embedding embeds multiple pixels in a patch to a single token, which reduces the token number and the cost of self-attention operations and develops long-range dependencies of small patches.}
    \label{fig:SSE}
\end{figure}

\subsection{Spatial-Shared Embedding} \label{sec:SSE}

Previous SR Transformers \cite{SwinIR, ELAN, CAT-R} use self-attention to model the relations between single pixels (\emph{i.e.}, the tokens) in a window. A larger window can bring a larger receptive field and explore more correlations between pixels, thus increasing the effectiveness of the self-attention mechanism. However, the computational overhead associated with increasing window size is enormous. As shown in Fig.~\ref{fig:SSE}(a), single-pixel embedding used in previous SR Transformers encodes each pixel as a token, and the computational cost is proportional to the square of the token number. In the $i$-th attention-head of recent window-based SR Transformers \cite{SwinIR, ELAN, CAT-R}, each pixel in the $S_i \times S_i$ window is embedded into a token with $C_i$ channels. The token number is $T_i=S_i^2$, and the FLOPs required to calculate the $i$-th attention map are
\begin{equation}
    \text{FLOPs}_\text{previous}=T_i^2 C_i=(S_i^2)^2 C_i=S_i^4 C_i.\label{eq:embed1}
\end{equation}

To enhance the efficiency of feature embedding in self-attention, we propose spatial-shared embedding as a feature embedding method instead of pixel-embedding used in previous Transformers. As shown in Fig.~\ref{fig:SSE}(b), spatial-shared embedding uses spatial information sharing to embed patches composed of multiple adjacent pixels within a window into the same token. It can enlarge the receptive field and embed features at different scales while maintaining the overall computational cost of self-attention operations.
In the $i$-th head of the proposed spatial-shared embedding, each $P_i \times P_i$ patch in the $S_i \times S_i$ window is seen as a token with $P_i^2C_i$ channels. It encodes several pixels into one token; thus, the spatial information in each patch is shared and is converted into the channel dimension. This can be implemented using pixel-unshuffle \cite{PixelUnshuffle}. The token number is $T_i=S_i^2/P_i^2$ and the FLOPs required to calculate the $i$-th attention map are
\begin{equation}
    \text{FLOPs}_\text{SSE}=(\frac{S_i^2}{P_i^2})^2 (P_i^2C_i)=\frac{S_i^4 C_i}{P_i^2}.\label{eq:embed2}
\end{equation}

Equations~\eqref{eq:embed1}~and~\eqref{eq:embed2} show that spatial-shared embedding can significantly reduce the amount of calculation using a larger patch size $P_i$. Note that the computational complexity of Eqs.~\eqref{eq:A}~and~\eqref{eq:V} is equal in our information-shared Transformer block, and Eq.~\eqref{eq:embed2} is equally applicable for these two types of self-attention operations. Our spatial-shared embedding reduces the computational complexity of all the self-attention operations. To ensure the diversity of spatial information, information-shared Transformer blocks use different window sizes $S_i$ and patch sizes $P_i$ in different self-attention heads. $S_i$ can be 4, 8, and 16, for example. $P_i$ can be 1, 2, and 4, for example. $P_i$ must be a factor of $S_i$. As shown in Fig.~\ref{fig:frame}, spatial-shared embedding is used in both the attention extraction module and feature enhancement module to capture the relation between patches in different sizes and reduce the computational cost. 

Our spatial-shared embedding also uses window shift operation in even-numbered information-shared Transformer blocks to suppress window artifacts, following previous window-based SR Transformers \cite{SwinIR, ELAN}. In each self-attention head of even-numbered information-shared Transformer blocks, windows are shifted to the bottom and right for $S_i/2$ pixels, respectively, in spatial-shared embedding, and are shifted back in the inverse spatial-shared embedding after the self-attention operations.

\section{Experiments} \label{sec:exp}
In this section, we first report the settings and results of our information-shared Transformer on lightweight and classic SR tasks. Then we discuss the proposed channel-shared gate and spatial-shared embedding, and compare them with commonly-used designs to verify their effectiveness and efficiency in the Transformer framework. Finally, we extend our method to image denoising and image deblurring tasks to further demonstrate its performance and efficiency.

\subsection{Experimental Setup}
We design our information-shared Transformer models in three different sizes for efficient SR and mainly compare them with efficient SR methods to verify their effectiveness and efficiency. We will successively introduce the comparison methods, training and test datasets, evaluation metrics, and implementation details of our information-shared Transformer models.

\vspace{5pt}\noindent\textbf{Comparison methods.} For extremely lightweight SR tasks with a tiny model, we design IST-tiny and compare it with tiny SR methods RLFN \cite{RLFN}, BSRN \cite{BSRN}, VapSR \cite{VapSR}, SAFMN \cite{SAFMN}, and DIPNet \cite{DIPNet}. RLFN and BSRN are winner models in the NTIRE 2022 efficient SR challenge \cite{NTIRE}, and DIPNet is a winner model in the NTIRE 2023 efficient SR challenge \cite{NTIRE2023}. VapSR uses large kernel convolution to increase the receptive field and achieves good results by stacking simple and efficient pixel attention modules. Note that it is difficult for Transformers to outperform CNN-based methods on tiny-sized models due to the huge computations of the self-attention operations. The above state-of-the-art methods are all CNN-based methods rather than Transformer-based methods. Our IST-tiny is a Transformer-based method and is set to have similar FLOPs as VapSR. 

For the lightweight SR task with a light model, we design IST-light and compare it with state-of-the-art light SR methods, including SwinIR-light \cite{SwinIR}, ELAN-light \cite{ELAN}, DLGSANet-light \cite{DLGSANet}, and SPIN \cite{SPIN}. These four methods are Transformer-based methods. IST-light has similar FLOPs and Params as ELAN-light. 

To validate the generalizability of the proposed method, we also enlarge our model to compare it with large models in the classic SR task. We design IST and compare it with representative Transformer-based SR methods, including SwinIR \cite{SwinIR} and CAT-R \cite{CAT-R}, and representative CNN-based SR methods, including EDSR \cite{EDSR}, RDN \cite{RDN}, RCAN \cite{RCAN}, SAN \cite{SAN}, and IGNN \cite{IGNN}. We adjust the number of blocks and channels to make IST have similar FLOPs and Params as SwinIR.

\vspace{5pt}\noindent\textbf{Dataset and evaluation.} We train our IST-tiny, IST-light, and IST on DF2K (DIV2K \cite{DIV2K} and Flickr2K \cite{F2K}) with a total of 3450 images, following SwinIR \cite{SwinIR}, CAT-R \cite{CAT-R}, and VapSR \cite{VapSR}. Benchmark datasets for evaluation include Set5 \cite{Set5}, Set14 \cite{Set14}, BSD100 \cite{BSD100}, Urban100 \cite{Urban100}, and Manga109 \cite{Manga109} with three upscaling factors, \emph{i.e.}, $\times$2, $\times$3, and $\times$4. The low-resolution images are generated by bicubic downsampling. Note that the comparison light SR models SwinIR-light \cite{SwinIR}, ELAN-light \cite{ELAN}, DLGSANet-light \cite{DLGSANet}, and SPIN \cite{SPIN} are trained only on DIV2K \cite{DIV2K}. For a fair comparison, we also provide an information-shared Transformer model IST-light*, which has the same size and architecture as our IST-light but is trained only on DIV2K.

Peak signal-to-noise ratio (PSNR) and structural similarity (SSIM) \cite{SSIM} are used as evaluation metrics, which are calculated on the Y channel after converting RGB to YCbCr format. For efficiency comparison, we report parameter counts (Params) and floating-point operations (FLOPs) at inference. FLOPs are measured when inferring a single 720P (1280$\times$720) output image with red, green, and blue channels.

\vspace{5pt}\noindent\textbf{Implementation details.} Each information-shared Transformer block in our models has 6 self-attention heads with window sizes $S_i=[4, 8, 16, 16, 16, 16]$ and patch sizes $P_i=[1, 1, 1, 4, 2, 1]$ for spatial-shared embedding. Each head has the same number of channels, and the total number $C_\text{SA}$ equals the block's channel number $C_\text{block}$. Other details are shown in Table \ref{tab:detail}.

\begin{table}[]\footnotesize
\centering
\vspace{-1mm}
	\caption{The numbers of blocks, channels, and parameters of our information-shared Transformer models. $N_\text{block}$ is the number of information-shared Transformer blocks. $C_\text{block}$ and $C_\text{SA}$ are the channel numbers of the information-shared Transformer blocks and the self-attention operations. $C_\text{CSG}$ is the channel number of implicit feature space in our channel-shared gate.} \vspace{1pt}
\begin{tabular}{c|ccc|c}
\hline
Model       & $N_\text{block}$ & $C_\text{block}=C_\text{SA}$ & $C_\text{CSG}$ & Params [K]  \\ \hline
IST-tiny  & 4                & 60                           & 77              & 239-258     \\
IST-light & 8                & 60                           & 97              & 581-600     \\
IST       & 16               & 180                          & 360             & 11582-11640 \\
 \hline
\end{tabular}\label{tab:detail}
\end{table}

We use $\times$80 data augmentation to train IST-tiny, IST-light, and IST-light* for 500 epochs, following ELAN-light \cite{ELAN}. The data augmentation includes random rotations of $90^\circ$, $180^\circ$, and $270^\circ$, and horizontal flipping. We use $\times$10 data augmentation to train IST for fair comparisons with SwinIR \cite{SwinIR} and CAT-R \cite{CAT-R}. Each input image is randomly cropped to 64$\times$64 size. Adam optimizer \cite{Adam} with default settings $\beta_1=0.9$ and $\beta_2=0.999$ is used to minimize the $L_1$ loss following previous works \cite{SwinIR, ELAN, CAT-R, VapSR}. For lightweight models IST-tiny, IST-light, and IST-light*, the batch size is set to 64, following SwinIR-light \cite{SwinIR}, ELAN-light \cite{ELAN}, and VapSR \cite{VapSR}. For the large model IST, the batch size is set to 32, following SwinIR \cite{SwinIR}, ELAN \cite{ELAN}, and CAT-R \cite{CAT-R}. The initial learning rate is set as $2\times10^{-4}$ and reduced by half at epochs 250, 400, 450, and 475, following ELAN and ELAN-light \cite{ELAN}.

\begin{table*}[]\small
	\centering
	\caption{Quantitative comparison of tiny models for efficient SR on five benchmarks. The output image size is 1280$\times$720 when measuring FLOPs for all the scales. The best and the second-best results are \textbf{highlighted} and {\ul underlined}.} \vspace{-1pt}
     \resizebox{.9\textwidth}{!}{
\begin{tabular}{c|c|cc|c|c|c|c|c}
\hline
\multirow{2}{*}{Scale}     & \multirow{2}{*}{Method} & Params       & FLOPs         & Set5 \cite{Set5}      & Set14 \cite{Set14}    & BSD100 \cite{BSD100}  & Urban100 \cite{Urban100} & Manga109 \cite{Manga109} \\
                           &                         & [K]          & [G]           & PSNR/SSIM             & PSNR/SSIM             & PSNR/SSIM             & PSNR/SSIM                & PSNR/SSIM                \\ \hline
\multirow{6}{*}{$\times$2} & RLFN \cite{RLFN}        & 527 & 115.4 & 38.07/0.9607 & 33.72/0.9187 & 32.22/0.9000 & 32.33/0.9299 & -/-                      \\
                           & BSRN \cite{BSRN}        & 332 & 73.0 & {\ul 38.10}/0.9610 & 33.74/0.9193 & 32.24/0.9006 & 32.34/0.9303 & {\ul 39.14}/{\ul 0.9782} \\
                           & VapSR \cite{VapSR}      & 329 & 74.0 & 38.08/{\ul 0.9612} & {\ul 33.77}/{\ul 0.9195} & {\ul 32.27}/{\ul 0.9011} & {\ul 32.45}/{\ul 0.9316} & -/-                      \\
                           & SAFMN \cite{SAFMN}      & \textbf{228} & \textbf{52.3} & 38.00/0.9605 & 33.54/0.9177 & 32.16/0.8995 & 31.84/0.9256 & 38.71/0.9771 \\
                           & DIPNet \cite{DIPNet}    & 527 & -             & 37.98/0.9605 & 33.66/0.9192 & 32.20/0.9002 & 32.31/0.9302 & 38.62/0.9770 \\
                           & IST-tiny (Ours)         & {\ul 239} & {\ul 70.7} & \textbf{38.20}/\textbf{0.9614} & \textbf{33.99}/\textbf{0.9216} & \textbf{32.33}/\textbf{0.9018} & \textbf{32.70}/\textbf{0.9337} & \textbf{39.29}/\textbf{0.9786} \\ \hline
\multirow{6}{*}{$\times$3} & RLFN \cite{RLFN}        & -   & -    & -/-                   & -/-                   & -/-                   & -/-                      & -/-                      \\
                           & BSRN \cite{BSRN}        & 340 & 33.3 & 34.46/0.9277 & 30.47/0.8449 & 29.18/0.8068 & 28.39/0.8567 & {\ul 34.05}/{\ul 0.9471} \\
                           & VapSR \cite{VapSR}      & 337 & 33.6 & {\ul 34.52}/{\ul 0.9284} & {\ul 30.53}/{\ul 0.8452} & {\ul 29.19}/{\ul 0.8077} & {\ul 28.43}/{\ul 0.8583} & -/-                      \\
                           & SAFMN \cite{SAFMN}      & \textbf{233} & \textbf{23.1} & 34.34/0.9267 & 30.33/0.8418 & 29.08/0.8048 & 27.95/0.8474 & 33.52/0.9437 \\
                           & DIPNet \cite{DIPNet}    & -   & -    & -/-                   & -/-                   & -/-                   & -/-                      & -/-                      \\
                           & IST-tiny (Ours)         & {\ul 247} & {\ul 32.0} & \textbf{34.59}/\textbf{0.9290} & \textbf{30.55}/\textbf{0.8463} & \textbf{29.24}/\textbf{0.8091} & \textbf{28.60}/\textbf{0.8620} & \textbf{34.25}/\textbf{0.9487} \\ \hline
\multirow{6}{*}{$\times$4} & RLFN \cite{RLFN}        & 527 & 29.8 & 32.24/0.8952 & 28.62/0.7813 & 27.60/0.7364 & 26.17/0.7877 & -/-                      \\
                           & BSRN \cite{BSRN}        & 352 & {\ul 19.4} & 32.35/0.8966 & 28.73/0.7847 & 27.65/0.7387 & 26.27/0.7908 & {\ul 30.84}/{\ul 0.9123} \\
                           & VapSR \cite{VapSR}      & 342 & 19.5 & {\ul 32.38}/\textbf{0.8978} & {\ul 28.77}/{\ul 0.7852} & {\ul 27.68}/{\ul 0.7398} & {\ul 26.35}/{\ul 0.7941} & -/-                      \\
                           & SAFMN \cite{SAFMN}      & \textbf{240} & \textbf{14.4} & 32.18/0.8948 & 28.60/0.7813 & 27.58/0.7359 & 25.97/0.7809 & 30.43/0.9063 \\
                           & DIPNet \cite{DIPNet}    & 543 & -             & 32.20/0.8950 & 28.58/0.7811 & 27.59/0.7364 & 26.16/0.7879 & 30.53/0.9087 \\
                           & IST-tiny (Ours)         & {\ul 258} & 19.6 & \textbf{32.39}/{\ul 0.8977} & \textbf{28.82}/\textbf{0.7867} & \textbf{27.70}/\textbf{0.7410} & \textbf{26.51}/\textbf{0.7986} & \textbf{31.00}/\textbf{0.9130} \\ \hline
\end{tabular}}\label{tab:tiny}
 \end{table*}

 \begin{table*}[]
	\centering
	\caption{Quantitative comparison of light models for efficient SR on five benchmarks. ``DF2K" dataset means DIV2K \cite{DIV2K} + Flickr2K \cite{F2K}. The output image size is 1280$\times$720 when measuring FLOPs for all the scales. The best and the second-best results are \textbf{highlighted} and {\ul underlined}, respectively.} \vspace{-1pt}
   \resizebox{\textwidth}{!}{
\begin{tabular}{c|c|c|cc|c|c|c|c|c}
\hline
\multirow{2}{*}{Scale}     & \multirow{2}{*}{Method}        & Training & Params       & FLOPs          & Set5 \cite{Set5}      & Set14 \cite{Set14}    & BSD100 \cite{BSD100}  & Urban100 \cite{Urban100} & Manga109 \cite{Manga109} \\
                           &                                & Dataset  & [K]          & [G]            & PSNR/SSIM             & PSNR/SSIM             & PSNR/SSIM             & PSNR/SSIM                & PSNR/SSIM                \\ \hline
\multirow{6}{*}{$\times$2} & SwinIR-light \cite{SwinIR}     & DIV2K    & 910 & 244.9 & 38.14/0.9611 & 33.86/0.9206 & 32.31/0.9012 & 32.76/0.9340 & 39.12/0.9783 \\
                           & ELAN-light \cite{ELAN}         & DIV2K    & 582 & {\ul 168.4} & 38.17/0.9611 & 33.94/0.9207 & 32.30/0.9012 & 32.76/0.9340 & 39.11/0.9782 \\
                           & DLGSANet-light \cite{DLGSANet} & DIV2K    & 745 & 170.2 & 38.20/0.9612 & 33.89/0.9203 & 32.30/0.9012 & {\ul 32.94}/0.9355 & {\ul 39.29}/0.9780 \\
                           & SPIN \cite{SPIN}               & DIV2K    & \textbf{497} & 359.1 & 38.20/0.9615 & 33.90/0.9215 & 32.31/0.9015 & 32.79/0.9340 & 39.18/{\ul 0.9784} \\
                           & IST-light* (Ours)               & DIV2K    & {\ul 581} & \textbf{165.5} & {\ul 38.27}/{\ul 0.9616} & {\ul 34.07}/{\ul 0.9218} & {\ul 32.35}/{\ul 0.9021} & 32.91/{\ul 0.9356} & 39.20/0.9782 \\
                           & IST-light (Ours)               & DF2K     & {\ul 581} & \textbf{165.5} & \textbf{38.35}/\textbf{0.9620} & \textbf{34.30}/\textbf{0.9241} & \textbf{32.44}/\textbf{0.9032} & \textbf{33.28}/\textbf{0.9388} & \textbf{39.67}/\textbf{0.9792} \\ \hline
\multirow{6}{*}{$\times$3} & SwinIR-light \cite{SwinIR}     & DIV2K    & 918 & 110.9 & 34.62/0.9289 & 30.54/0.8463 & 29.20/0.8082 & 28.66/0.8624 & 33.98/0.9478 \\
                           & ELAN-light \cite{ELAN}         & DIV2K    & 590 & 75.7 & 34.61/0.9288 & 30.55/0.8463 & 29.21/0.8081 & 28.69/0.8624 & 34.00/0.9478 \\
                           & DLGSANet-light \cite{DLGSANet} & DIV2K    & 752 & {\ul 75.4} & {\ul 34.70}/0.9295 & 30.58/0.8465 & 29.24/0.8089 & 28.83/0.8653 & 34.16/0.9483 \\
                           & SPIN \cite{SPIN}               & DIV2K    & \textbf{569} & 120.0 & 34.65/0.9293 & 30.57/0.8464 & 29.23/0.8089 & 28.71/0.8627 & 34.24/0.9489 \\
                           & IST-light* (Ours)               & DIV2K    & {\ul 589} & \textbf{73.7} & 34.68/{\ul 0.9299} & {\ul 30.66}/{\ul 0.8484} & {\ul 29.27}/{\ul 0.8105} & {\ul 28.87}/{\ul 0.8667} & {\ul 34.30}/{\ul 0.9496} \\
                           & IST-light (Ours)               & DF2K     & {\ul 589} & \textbf{73.7} & \textbf{34.85}/\textbf{0.9312} & \textbf{30.72}/\textbf{0.8497} & \textbf{29.35}/\textbf{0.8122} & \textbf{29.13}/\textbf{0.8721} & \textbf{34.78}/\textbf{0.9518} \\ \hline
\multirow{6}{*}{$\times$4} & SwinIR-light \cite{SwinIR}     & DIV2K    & 930 & 63.2 & 32.44/0.8976 & 28.77/0.7858 & 27.69/0.7406 & 26.47/0.7980 & 30.92/0.9151 \\
                           & ELAN-light \cite{ELAN}         & DIV2K    & 601 & {\ul 43.2} & 32.43/0.8975 & 28.78/0.7858 & 27.69/0.7406 & 26.54/0.7982 & 30.92/0.9150 \\
                           & DLGSANet-light \cite{DLGSANet} & DIV2K    & 761 & \textbf{42.5} & 32.54/0.8993 & 28.84/0.7871 & 27.73/0.7415 & 26.66/0.8033 & 31.13/0.9161 \\
                           & SPIN \cite{SPIN}               & DIV2K    & \textbf{555} & 68.0 & 32.48/0.8983 & 28.80/0.7862 & 27.70/0.7415 & 26.55/0.7998 & 30.98/0.9156 \\
                           & IST-light* (Ours)               & DIV2K    & {\ul 600} & 44.4 & {\ul 32.58}/{\ul 0.9000} & {\ul 28.85}/{\ul 0.7884} & {\ul 27.75}/{\ul 0.7430} & {\ul 26.72}/{\ul 0.8048} & {\ul 31.15}/{\ul 0.9173} \\
                           & IST-light (Ours)               & DF2K     & {\ul 600} & 44.4 & \textbf{32.62}/\textbf{0.9004} & \textbf{28.97}/\textbf{0.7908} & \textbf{27.82}/\textbf{0.7453} & \textbf{26.93}/\textbf{0.8110} & \textbf{31.61}/\textbf{0.9215} \\ \hline
\end{tabular}}\label{tab:light}
 \end{table*}
 
\begin{table*}[]\small
	\centering
	\caption{Efficiency comparison of large SR models for classic SR on five benchmarks. The output image size is 1280$\times$720 when measuring FLOPs for all the scales. The best and the second-best results are \textbf{highlighted} and {\ul underlined}.} \vspace{3pt}
\begin{tabular}{c|c|cc|c|c|c|c|c}
\hline
\multirow{2}{*}{scale}     & \multirow{2}{*}{Method} & Params         & FLOPs         & Set5 \cite{Set5}      & Set14 \cite{Set14}    & BSD100 \cite{BSD100}  & Urban100 \cite{Urban100} & Manga109 \cite{Manga109} \\
                           &                         & [M]            & [T]           & PSNR/SSIM             & PSNR/SSIM             & PSNR/SSIM             & PSNR/SSIM                & PSNR/SSIM                \\ \hline
\multirow{8}{*}{$\times$2} & EDSR \cite{EDSR}        & 40.73 & 9.39 & 38.11/0.9602 & 33.92/0.9195 & 32.32/0.9013 & 32.93/0.9351 & 39.10/0.9773 \\
                           & RDN \cite{RDN}          & 22.12 & 5.10 & 38.24/0.9614 & 34.01/0.9212 & 32.34/0.9017 & 32.89/0.9353 & 39.18/0.9780 \\
                           & RCAN \cite{RCAN}        & 15.45 & 3.53 & 38.27/0.9614 & 34.12/0.9216 & 32.41/0.9027 & 33.34/0.9384 & 39.44/0.9786 \\
                           & SAN \cite{SAN}          & 15.86 & {\ul 3.05} & 38.31/0.9620 & 34.07/0.9213 & 32.42/0.9028 & 33.10/0.9370 & 39.32/0.9792 \\
                           & IGNN \cite{IGNN}        & 49.51 & -/-           & 38.24/0.9613 & 34.07/0.9217 & 32.41/0.9025 & 33.23/0.9383 & 39.35/0.9786 \\
                           & SwinIR \cite{SwinIR}    & {\ul 11.75} & \textbf{2.90} & 38.42/0.9623 & 34.46/0.9250 & 32.53/0.9041 & 33.81/0.9427 & 39.92/0.9797 \\
                           & CAT-R \cite{CAT-R}      & 16.46 & 3.89 & {\ul 38.48}/{\ul 0.9625} & {\ul 34.53}/{\ul 0.9251} & {\ul 32.56}/{\ul 0.9045} & \textbf{34.08}/{\ul 0.9443} & {\ul 40.09}/{\ul 0.9804} \\
                           & IST (Ours)              & \textbf{11.58} & \textbf{2.90} & \textbf{38.52}/\textbf{0.9627} & \textbf{34.67}/\textbf{0.9264} & \textbf{32.57}/\textbf{0.9047} & {\ul 34.05}/\textbf{0.9444} & \textbf{40.14}/\textbf{0.9806} \\ \hline
\multirow{8}{*}{$\times$3} & EDSR \cite{EDSR}        & 43.68 & 4.47 & 34.65/0.9280 & 30.52/0.8462 & 29.25/0.8093 & 28.80/0.8653 & 34.17/0.9476 \\
                           & RDN \cite{RDN}          & 22.31 & 2.28 & 34.71/0.9296 & 30.57/0.8468 & 29.26/0.8093 & 28.80/0.8653 & 34.13/0.9484 \\
                           & RCAN \cite{RCAN}        & 15.63 & 1.59 & 34.74/0.9299 & 30.65/0.8482 & 29.32/0.8111 & 29.09/0.8702 & 34.44/0.9499 \\
                           & SAN \cite{SAN}          & 15.90 & 1.62 & 34.75/0.9300 & 30.59/0.8476 & 29.33/0.8112 & 28.93/0.8671 & 34.30/0.9494 \\
                           & IGNN \cite{IGNN}        & 49.51 & -/-           & 34.72/0.9298 & 30.66/0.8484 & 29.31/0.8105 & 29.03/0.8696 & 34.39/0.9496 \\
                           & SwinIR \cite{SwinIR}    & {\ul 11.94} & {\ul 1.32} & 34.97/0.9318 & 30.93/0.8534 & 29.46/0.8145 & 29.75/0.8826 & 35.12/0.9537 \\
                           & CAT-R \cite{CAT-R}      & 16.64 & 1.74 & {\ul 34.99}/{\ul 0.9320} & {\ul 31.00}/{\ul 0.8539} & {\ul 29.49}/{\ul 0.8154} & \textbf{29.91}/{\ul 0.8848} & {\ul 35.29}/{\ul 0.9542} \\
                           & IST (Ours)              & \textbf{11.61} & \textbf{1.28} & \textbf{35.05}/\textbf{0.9328} & \textbf{31.01}/\textbf{0.8544} & \textbf{29.50}/\textbf{0.8161} & {\ul 29.89}/\textbf{0.8849} & \textbf{35.44}/\textbf{0.9550} \\ \hline
\multirow{8}{*}{$\times$4} & EDSR \cite{EDSR}        & 43.09 & 2.90 & 32.46/0.8968 & 28.80/0.7876 & 27.71/0.7420 & 26.64/0.8033 & 31.02/0.9148 \\
                           & RDN \cite{RDN}          & 22.27 & 1.31 & 32.47/0.8990 & 28.81/0.7871 & 27.72/0.7419 & 26.61/0.8028 & 31.00/0.9151 \\
                           & RCAN \cite{RCAN}        & 15.59 & 0.92 & 32.63/0.9002 & 28.87/0.7889 & 27.77/0.7436 & 26.82/0.8087 & 31.22/0.9173 \\
                           & SAN \cite{SAN}          & 15.86 & 0.94 & 32.64/0.9003 & 28.92/0.7888 & 27.78/0.7436 & 26.79/0.8068 & 31.18/0.9169 \\
                           & IGNN \cite{IGNN}        & 49.51 & -/-           & 32.57/0.8998 & 28.85/0.7891 & 27.77/0.7434 & 26.84/0.8090 & 31.28/0.9182 \\
                           & SwinIR \cite{SwinIR}    & {\ul 11.90} & \textbf{0.74} & {\ul 32.92}/{\ul 0.9044} & {\ul 29.09}/0.7950 & 27.92/0.7489 & 27.45/0.8254 & 32.03/0.9260 \\
                           & CAT-R \cite{CAT-R}      & 16.60 & 1.10 & 32.89/{\ul 0.9044} & \textbf{29.13}/\textbf{0.7955} & {\ul 27.95}/{\ul 0.7500} & \textbf{27.62}/\textbf{0.8292} & {\ul 32.16}/{\ul 0.9269} \\
                           & IST (Ours)              & \textbf{11.64} & {\ul 0.76} & \textbf{33.00}/\textbf{0.9052} & \textbf{29.13}/{\ul 0.7954} & \textbf{27.96}/\textbf{0.7501} & {\ul 27.57}/{\ul 0.8278} & \textbf{32.27}/\textbf{0.9276} \\ \hline
\end{tabular}\label{tab:normal}
\end{table*}


\begin{figure*}[]
    \centering
    \vspace{-5pt}

        \subfigure{
    \scriptsize
    \centering
      \setlength{\tabcolsep}{0.4mm}
      \renewcommand{\arraystretch}{0.8}
      \begin{minipage}[t]{0.2\linewidth}
      \vspace{0mm}
      \begin{tabular}{c}
      \includegraphics[width=1.23\linewidth]{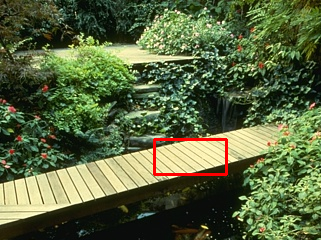}\\
      BSD100: 148026 ($\times$4)
      \end{tabular}
      \end{minipage}
     \begin{minipage}[t]{0.715\linewidth}
     \flushright
     \vspace{0mm}
        \begin{tabular}{cccccc}
       \includegraphics[width=1.115in]{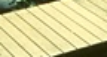}
       &\includegraphics[width=1.115in]{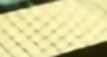}
       &\includegraphics[width=1.115in]{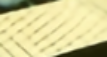}
       &\includegraphics[width=1.115in]{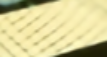}
       \\
        HR (GT) &RLFN \cite{RLFN} &BSRN \cite{BSRN} &VapSR \cite{VapSR}\\
       
       \includegraphics[width=1.115in]{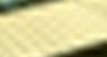}
       &\includegraphics[width=1.115in]{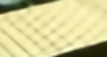}
       &\includegraphics[width=1.115in]{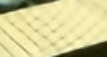}
       &\includegraphics[width=1.115in]{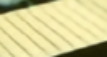}
       \\
        Bicubic &SAFMN \cite{SAFMN} &DIPNet \cite{DIPNet} &IST-tiny (Ours)
      \end{tabular}
     \end{minipage}
    }\vspace{-10pt}

    \subfigure{
    \scriptsize
    \centering
      \setlength{\tabcolsep}{0.4mm}
      \renewcommand{\arraystretch}{0.8}
      \begin{minipage}[t]{0.2\linewidth}
      \vspace{0mm}
      \begin{tabular}{c}
      \includegraphics[width=1.23\linewidth]{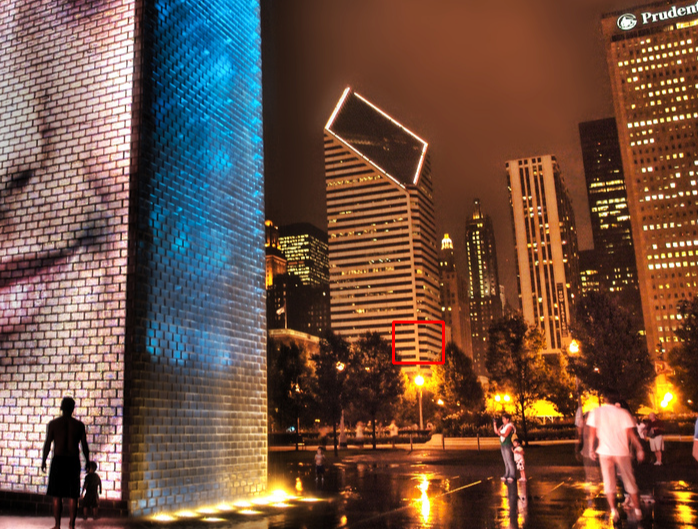}\\
      Urban100: img\_076 ($\times$4)
      \end{tabular}
      \end{minipage}
     \begin{minipage}[t]{0.715\linewidth}
     \flushright
     \vspace{0mm}
      \begin{tabular}{cccccc}
       \includegraphics[width=1.115in]{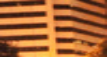}
       &\includegraphics[width=1.115in]{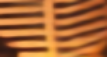}
       &\includegraphics[width=1.115in]{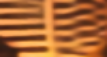}
       &\includegraphics[width=1.115in]{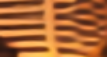}
       \\
        HR (GT) &RLFN \cite{RLFN} &BSRN \cite{BSRN} &VapSR \cite{VapSR}\\
       
       \includegraphics[width=1.115in]{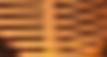}
       &\includegraphics[width=1.115in]{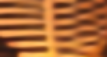}
       &\includegraphics[width=1.115in]{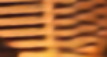}
       &\includegraphics[width=1.115in]{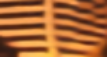}
       \\
        Bicubic &SAFMN \cite{SAFMN} &DIPNet \cite{DIPNet} &IST-tiny (Ours)
      \end{tabular}
     \end{minipage}
    }
     \vspace{-10pt}

            \subfigure{
    \scriptsize
    \centering
      \setlength{\tabcolsep}{0.4mm}
      \renewcommand{\arraystretch}{0.8}
      \begin{minipage}[t]{0.2\linewidth}
      \vspace{0mm}
      \begin{tabular}{c}
      \includegraphics[width=1.23\linewidth]{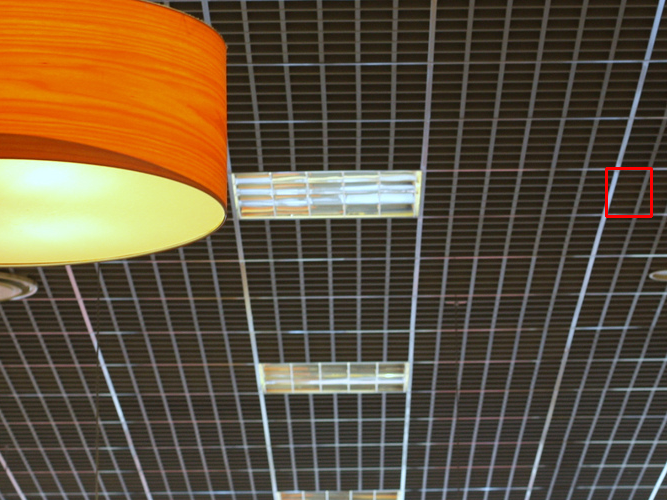}\\
      Urban100: img\_044 ($\times$4)
      \end{tabular}
      \end{minipage}
     \begin{minipage}[t]{0.715\linewidth}
     \flushright
     \vspace{0mm}
      \begin{tabular}{cccccc}
       \includegraphics[width=1.115in]{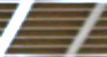}
       &\includegraphics[width=1.115in]{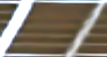}
       &\includegraphics[width=1.115in]{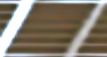}
       &\includegraphics[width=1.115in]{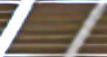}
       \\
        HR (GT) &RLFN \cite{RLFN} &BSRN \cite{BSRN} &VapSR \cite{VapSR}\\
       
       \includegraphics[width=1.115in]{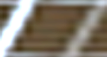}
       &\includegraphics[width=1.115in]{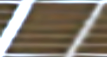}
       &\includegraphics[width=1.115in]{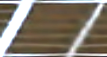}
       &\includegraphics[width=1.115in]{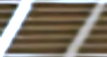}
       \\
        Bicubic &SAFMN \cite{SAFMN} &DIPNet \cite{DIPNet} &IST-tiny (Ours)
      \end{tabular}
     \end{minipage}
    }
    \vspace{-3mm}
     \caption{Visual comparison of tiny SR methods on BSD100 \cite{BSD100} and Urban100 \cite{Urban100} benchmarks.}\label{fig:tiny}
\end{figure*}

\begin{figure*}[]
    \centering
    \vspace{-5pt}

    \subfigure{
    \scriptsize
    \centering
      \setlength{\tabcolsep}{0.4mm}
      \renewcommand{\arraystretch}{0.8}
      \begin{minipage}[t]{0.2\linewidth}
      \vspace{0mm}
      \begin{tabular}{c}
      \includegraphics[width=1.23\linewidth]{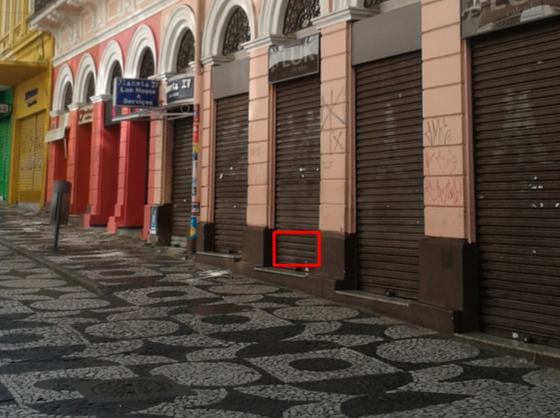}\\
      Urban100: img\_089 ($\times$4)
      \end{tabular}
      \end{minipage}
     \begin{minipage}[t]{0.715\linewidth}
     \flushright
     \vspace{0mm}
      \begin{tabular}{cccccc}
       \includegraphics[width=1.115in]{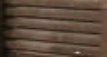}
       &\includegraphics[width=1.115in]{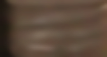}
       &\includegraphics[width=1.115in]{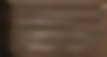}
       &\includegraphics[width=1.115in]{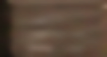}
       \\
        HR (GT) &SwinIR-light \cite{SwinIR} &ELAN-light \cite{ELAN} &DLGSANet \cite{DLGSANet}\\
       
       \includegraphics[width=1.115in]{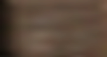}
       &\includegraphics[width=1.115in]{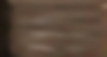}
       &\includegraphics[width=1.115in]{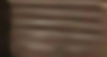}
       &\includegraphics[width=1.115in]{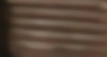}
       \\
        Bicubic &SPIN \cite{SPIN} &IST-light* (Ours) &IST-light (Ours)
      \end{tabular}
     \end{minipage}
    }
     \vspace{-10pt}

    \subfigure{
    \scriptsize
    \centering
      \setlength{\tabcolsep}{0.4mm}
      \renewcommand{\arraystretch}{0.8}
      \begin{minipage}[t]{0.2\linewidth}
      \vspace{0mm}
      \begin{tabular}{c}
      \includegraphics[width=1.23\linewidth]{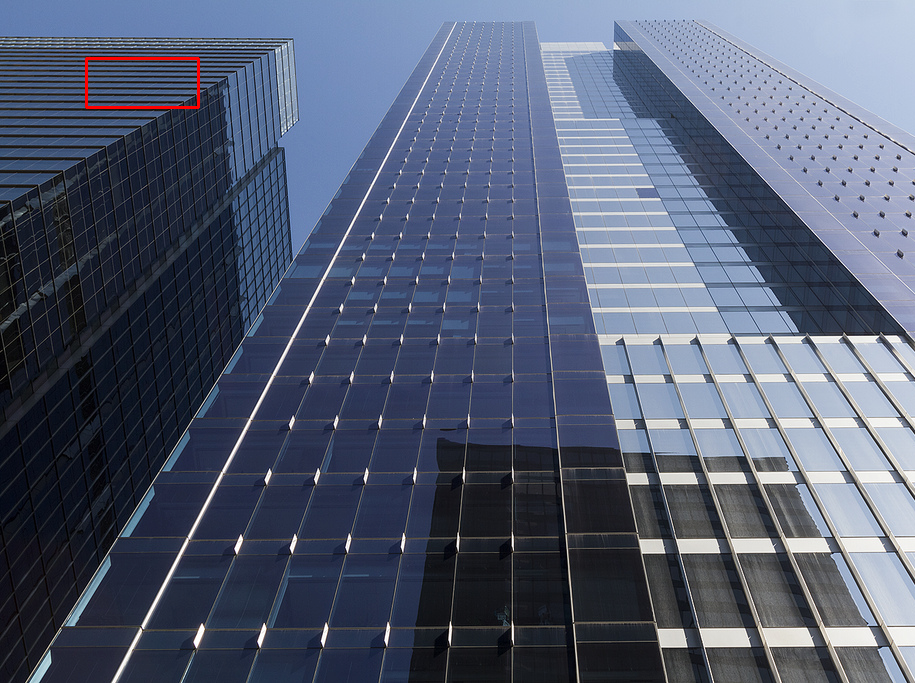}\\
      Urban100: img\_033 ($\times$4)
      \end{tabular}
      \end{minipage}
     \begin{minipage}[t]{0.715\linewidth}
     \flushright
      \vspace{0mm}
      \begin{tabular}{cccccc}
       \includegraphics[width=1.115in]{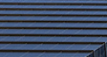}
       &\includegraphics[width=1.115in]{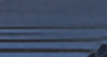}
       &\includegraphics[width=1.115in]{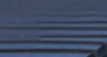}
       &\includegraphics[width=1.115in]{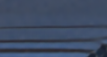}
       \\
        HR (GT) &SwinIR-light \cite{SwinIR} &ELAN-light \cite{ELAN} &DLGSANet \cite{DLGSANet}\\
       
       \includegraphics[width=1.115in]{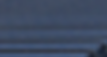}
       &\includegraphics[width=1.115in]{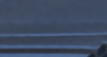}
       &\includegraphics[width=1.115in]{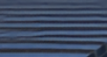}
       &\includegraphics[width=1.115in]{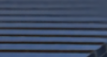}
       \\
        Bicubic &SPIN \cite{SPIN} &IST-light* (Ours) &IST-light (Ours)
      \end{tabular}
     \end{minipage}
    }
     \vspace{-10pt}

     \subfigure{
    \scriptsize
    \centering
      \setlength{\tabcolsep}{0.4mm}
      \renewcommand{\arraystretch}{0.8}
      \begin{minipage}[t]{0.2\linewidth}
      \vspace{0mm}
      \begin{tabular}{c}
      \includegraphics[width=1.23\linewidth]{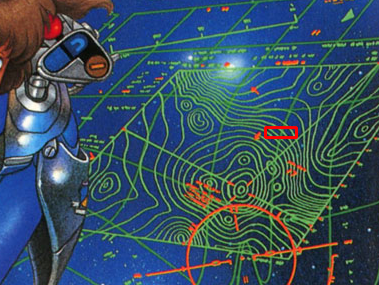}\\
      Manga109: ARMS ($\times$4)
      \end{tabular}
      \end{minipage}
     \begin{minipage}[t]{0.715\linewidth}
     \flushright
     \vspace{0mm}
      \begin{tabular}{cccccc}
       \includegraphics[width=1.115in]{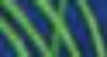}
       &\includegraphics[width=1.115in]{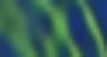}
       &\includegraphics[width=1.115in]{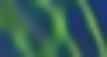}
       &\includegraphics[width=1.115in]{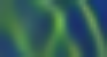}
       \\
        HR (GT) &SwinIR-light \cite{SwinIR} &ELAN-light \cite{ELAN} &DLGSANet \cite{DLGSANet}\\
       
       \includegraphics[width=1.115in]{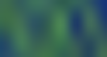}
       &\includegraphics[width=1.115in]{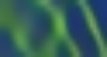}
       &\includegraphics[width=1.115in]{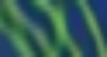}
       &\includegraphics[width=1.115in]{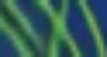}
       \\
        Bicubic &SPIN \cite{SPIN} &IST-light* (Ours) &IST-light (Ours)
      \end{tabular}
     \end{minipage}
    }
    \vspace{-3mm}
     \caption{Visual comparison of light SR methods on Urban100 \cite{Urban100} and Manga109 \cite{Manga109} benchmarks.}\label{fig:light}
\end{figure*}

\begin{figure*}[]
    \centering
    \vspace{-5pt}
    \subfigure{
    \scriptsize
    \centering
      \setlength{\tabcolsep}{0.4mm}
      \renewcommand{\arraystretch}{0.8}
      \begin{minipage}[t]{0.2\linewidth}
      \vspace{0mm}
      \begin{tabular}{c}
      \includegraphics[width=1.07\linewidth]{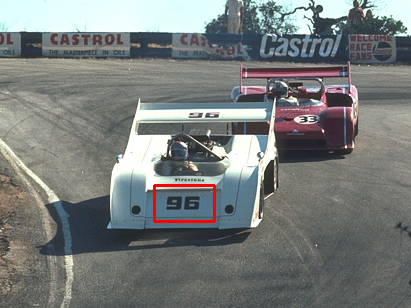}\\
      BSD100: 21077 ($\times$4)
      \end{tabular}
      \end{minipage}
     \begin{minipage}[t]{0.715\linewidth}
     \flushright
     \vspace{0mm}
      \begin{tabular}{ccccc}
       \includegraphics[width=0.93in]{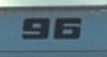}
       &\includegraphics[width=0.93in]{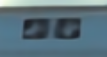}
       &\includegraphics[width=.93in]{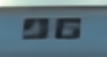}
       &\includegraphics[width=.93in]{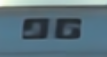}
       &\includegraphics[width=.93in]{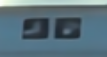}
       \\
        HR (GT) &EDSR \cite{EDSR} &RDN \cite{RDN} &RCAN \cite{RCAN}  &SAN \cite{SAN}\\
       
       \includegraphics[width=0.93in]{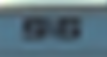}
       &\includegraphics[width=.93in]{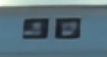}
       &\includegraphics[width=.93in]{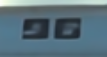}
       &\includegraphics[width=.93in]{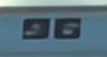}
       &\includegraphics[width=.93in]{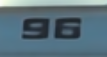}
       \\
        Bicubic &IGNN \cite{IGNN} &SwinIR \cite{SwinIR} &CAT-R \cite{CAT-R} &IST (Ours)
      \end{tabular}
     \end{minipage}
    }
    \vspace{-10pt}

    \subfigure{
    \scriptsize
    \centering
      \setlength{\tabcolsep}{0.4mm}
      \renewcommand{\arraystretch}{0.8}
      \begin{minipage}[t]{0.2\linewidth}
      \vspace{0mm}
      \begin{tabular}{c}
      \includegraphics[width=1.07\linewidth]{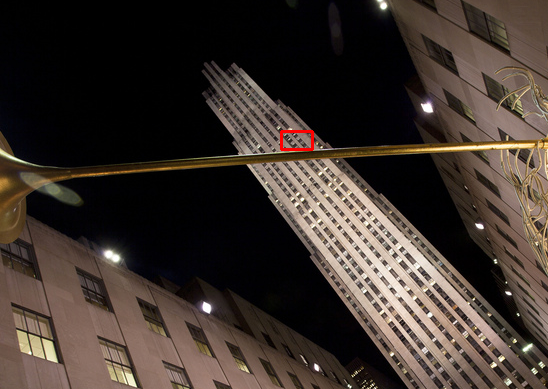}\\
      Urban100: img\_031 ($\times$4)
      \end{tabular}
      \end{minipage}
     \begin{minipage}[t]{0.715\linewidth}
     \flushright
     \vspace{0mm}
      \begin{tabular}{cccccc}
       \includegraphics[width=0.93in]{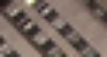}
       &\includegraphics[width=0.93in]{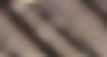}
       &\includegraphics[width=.93in]{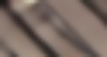}
       &\includegraphics[width=.93in]{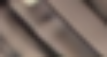}
       &\includegraphics[width=.93in]{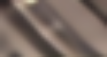}
       \\
        HR (GT) &EDSR \cite{EDSR} &RDN \cite{RDN} &RCAN \cite{RCAN}  &SAN \cite{SAN}\\
       
       \includegraphics[width=0.93in]{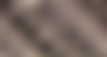}
       &\includegraphics[width=.93in]{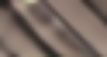}
       &\includegraphics[width=.93in]{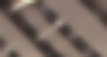}
       &\includegraphics[width=.93in]{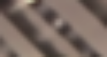}
       &\includegraphics[width=.93in]{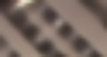}
       \\
        Bicubic &IGNN \cite{IGNN} &SwinIR \cite{SwinIR} &CAT-R \cite{CAT-R} &IST (Ours)
      \end{tabular}
     \end{minipage}
    }
    \vspace{-10pt}

    \subfigure{
    \scriptsize
    \centering
      \setlength{\tabcolsep}{0.4mm}
      \renewcommand{\arraystretch}{0.8}
      \begin{minipage}[t]{0.2\linewidth}
      \vspace{0mm}
      \begin{tabular}{c}
      \includegraphics[width=1.07\linewidth]{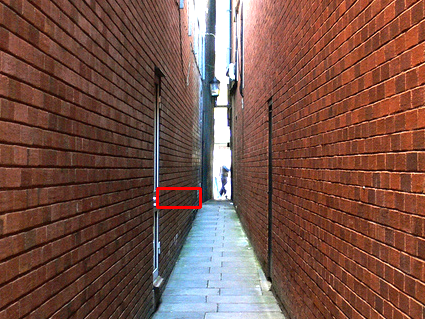}\\
      Urban100: img\_038 ($\times$4)
      \end{tabular}
      \end{minipage}
     \begin{minipage}[t]{0.715\linewidth}
     \flushright
     \vspace{0mm}
      \begin{tabular}{cccccc}
       \includegraphics[width=0.93in]{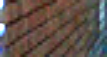}
       &\includegraphics[width=0.93in]{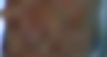}
       &\includegraphics[width=.93in]{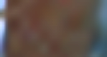}
       &\includegraphics[width=.93in]{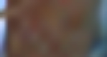}
       &\includegraphics[width=.93in]{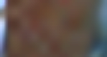}
       \\
        HR (GT) &EDSR \cite{EDSR} &RDN \cite{RDN} &RCAN \cite{RCAN}  &SAN \cite{SAN}\\
       
       \includegraphics[width=0.93in]{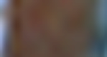}
       &\includegraphics[width=.93in]{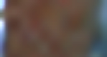}
       &\includegraphics[width=.93in]{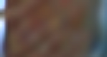}
       &\includegraphics[width=.93in]{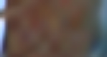}
       &\includegraphics[width=.93in]{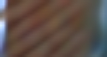}
       \\
        Bicubic &IGNN \cite{IGNN} &SwinIR \cite{SwinIR} &CAT-R \cite{CAT-R} &IST (Ours)
      \end{tabular}
     \end{minipage}
    }
    \vspace{-10pt}

    \subfigure{
    \scriptsize
    \centering
      \setlength{\tabcolsep}{0.4mm}
      \renewcommand{\arraystretch}{0.8}
      \begin{minipage}[t]{0.2\linewidth}
      \vspace{0mm}
      \begin{tabular}{c}
      \includegraphics[width=1.07\linewidth]{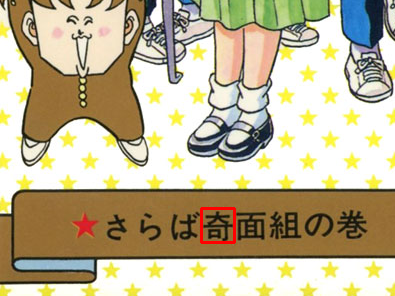}\\
      Manga109: Highschool...vol20 ($\times$4)
      \end{tabular}
      \end{minipage}
     \begin{minipage}[t]{0.715\linewidth}
     \flushright
     \vspace{0mm}
      \begin{tabular}{cccccc}
       \includegraphics[width=0.93in]{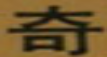}
       &\includegraphics[width=0.93in]{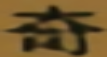}
       &\includegraphics[width=.93in]{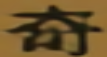}
       &\includegraphics[width=.93in]{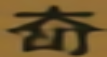}
       &\includegraphics[width=.93in]{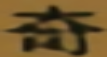}
       \\
        HR (GT) &EDSR \cite{EDSR} &RDN \cite{RDN} &RCAN \cite{RCAN}  &SAN \cite{SAN}\\
       
       \includegraphics[width=0.93in]{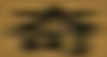}
       &\includegraphics[width=.93in]{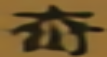}
       &\includegraphics[width=.93in]{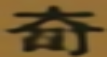}
       &\includegraphics[width=.93in]{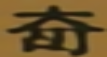}
       &\includegraphics[width=.93in]{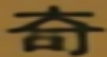}
       \\
        Bicubic &IGNN \cite{IGNN} &SwinIR \cite{SwinIR} &CAT-R \cite{CAT-R} &IST (Ours)
      \end{tabular}
     \end{minipage}
    }
     \caption{Visual comparison of large SR methods on BSD100 \cite{BSD100}, Urban100 \cite{Urban100}, and Manga109 \cite{Manga109} benchmarks.}\label{fig:large}
\end{figure*}

\subsection{Main Results}
We compare our information-shared Transformer models with state-of-the-art SR methods. We first report quantitative results and then present visual comparisons.

\vspace{5pt}\noindent\textbf{Results of tiny models.}
CNN-based methods \cite{IMDN, RFDN, BSRN, RLFN, VapSR} are always the mainstream and the most efficient methods in the extremely lightweight SR task. Because of the heavy computational cost of self-attention operations, Transformer is barely used in this setting. Powered by the proposed channel-shared gate and spatial-shared embedding, IST-tiny gets good expression ability even with only 4 information-shared Transformer blocks. As shown in Table~\ref{tab:tiny}, IST-tiny outperforms RLFN \cite{RLFN}, BSRN \cite{BSRN}, and VapSR \cite{VapSR} with similar or fewer parameters and calculations. It outperforms DIPNet \cite{DIPNet} with about half as many parameters. Compared with SAFMN \cite{SAFMN}, our IST-tiny has similar parameters and achieves up to 0.86 dB higher PSNR. These results demonstrate the effectiveness of our Transformer-based design at a small model size. 

The attention matrix multiplications introduce no trainable parameters beyond the feature projections. Our IST-tiny has fewer parameters than most compared CNN-based tiny models, supporting deployment on memory-constrained platforms.

\vspace{5pt}\noindent\textbf{Results of light models.} As shown in Table~\ref{tab:light}, IST-light* and IST-light outperform SwinIR-light \cite{SwinIR}, ELAN-light \cite{ELAN}, and DLGSANet-light \cite{DLGSANet} with comparable model sizes and computational costs. Compared with SPIN \cite{SPIN}, our IST-light* and IST-light have 35\% to 54\% fewer FLOPs and achieve better performances.  When trained on the DIV2K dataset with the same settings as ELAN-light, IST-light* exceeds ELAN-light by 0.06--0.30 dB PSNR across all five benchmarks. When trained on the larger dataset DF2K \cite{DIV2K, F2K}, IST-light gains a further 0.04--0.48 dB PSNR over IST-light* across the five benchmarks. It shows that our information-shared Transformer models can achieve much better performance by seeing more data. 

\vspace{5pt}\noindent\textbf{Results of large models.}
As shown in Table~\ref{tab:normal}, the three Transformer-based models (\emph{i.e.}, SwinIR \cite{SwinIR}, CAT-R \cite{CAT-R}, and our IST) substantially outperform the CNN-based methods, benefiting from the advantage of self-attention mechanisms. Based on the previous Transformer methods, the proposed channel-shared gate and spatial-shared embedding make the network achieve better efficiency. IST outperforms SwinIR with similar parameters and calculations. Compared with CAT-R, IST provides similar or better results with about 30\% fewer parameters and calculations. The results show that our channel-shared gate and spatial-shared embedding are also effective in large SR models.

\vspace{5pt}\noindent\textbf{Visual comparison.}
With the proposed channel-shared gate and spatial-shared embedding, our information-shared Transformer models have a strong ability to extract and enhance different types of features. As shown in Figs.~\ref{fig:tiny} and~\ref{fig:light}, our IST-tiny, IST-light and IST-light* can reconstruct high-frequency information from extreme degradation, in which the reconstructed textures of most previous methods are incorrect (\emph{e.g.}, top 2 rows of Fig.~\ref{fig:tiny}) or unclear (\emph{e.g.}, the third row of Fig.~\ref{fig:tiny}). Fig.~\ref{fig:light} shows that IST-light can reconstruct more details than IST-light* by seeing more training data from the Flickr2K dataset \cite{F2K}. Fig.~\ref{fig:large} shows that our IST can also outperform other large SR models in complex conditions, such as characters and stripe patterns.

\begin{table*}[]
	\centering
	\caption{Effects of different connection modules (in Fig.~\ref{fig:CSG}) used between two adjacent self-attention operations. Default settings are used in MLP, LFE, VAB, and GDFN. We adjust ISTB numbers to make the models have similar computational costs. Params and FLOPs indicate the whole $\times$2 SR network's model size and computational cost here.} \vspace{-3pt}
  \resizebox{\textwidth}{!}{
\begin{tabular}{c|cc|c|c|c|c|c}
\hline
\multirow{2}{*}{connection module} & Params       & FLOPs         & Set5 \cite{Set5}      & Set14 \cite{Set14}   & BSD100 \cite{BSD100}   & Urban100 \cite{Urban100}   & Manga109 \cite{Manga109}             \\
                           & {[}K{]}      & {[}G{]}       & PSNR/SSIM             & PSNR/SSIM             & PSNR/SSIM             & PSNR/SSIM             & PSNR/SSIM             \\ \hline
None                       & \textbf{176} & 75.7 & 37.26/0.9577 & 32.86/0.9114 & 31.66/0.8928 & 30.47/0.9108 & 36.86/0.9725 \\
MLP (SwinIR \cite{SwinIR})               & 240 & {\ul 71.3} & 37.69/0.9595 & 33.21/0.9148 & 31.96/0.8969 & 31.36/0.9207 & 37.90/0.9755 \\
LFE (ELAN \cite{ELAN})                 & 240 & {\ul 71.3} & 38.00/0.9607 & 33.55/0.9179 & 32.18/0.8999 & 31.97/0.9276 & 38.60/0.9773 \\
VAB (VapSR \cite{VapSR})                & {\ul 239} & \textbf{70.7} & 38.06/0.9609 & 33.71/0.9188 & 32.22/0.9004 & 32.17/0.9290 & 38.87/0.9778 \\
GDFN (Restormer \cite{Restormer})        & 251 & 72.5 & 38.09/{\ul 0.9611} & 33.72/0.9192 & 32.25/0.9007 & 32.27/0.9300 & 38.96/{\ul 0.9780} \\ \hline
CSG w./o. channel sharing  & 287 & 81.9 & \textbf{38.21}/\textbf{0.9614} & {\ul 33.95}/{\ul 0.9212} & \textbf{32.34}/\textbf{0.9019} & \textbf{32.74}/\textbf{0.9339} & \textbf{39.30}/\textbf{0.9786} \\
CSG (Ours)                 & {\ul 239} & \textbf{70.7} & {\ul 38.20}/\textbf{0.9614} & \textbf{33.99}/\textbf{0.9216} & {\ul 32.33}/{\ul 0.9018} & {\ul 32.70}/{\ul 0.9337} & {\ul 39.29}/\textbf{0.9786} \\ \hline
\end{tabular}}\label{tab:connection}
 \end{table*}

\subsection{Discussion on Channel-Shared Gate}
We compare our channel-shared gate with other connection modules and visualize the convolution kernel and the feature maps in it. Then we discuss the effect of the normalization and activation used in it.

\vspace{5pt}\noindent\textbf{Comparison with other connection modules.}
To test the efficiency of our channel-shared gate as a connection module in Transformer, we remove it and change it to other commonly-used convolutional modules shown in Fig.~\ref{fig:CSG}. We also conduct an ablation on the channel information-sharing mechanism in our channel-shared gate. The results are shown in Table~\ref{tab:connection}. 

Firstly, all connection modules between attention layers were removed. The deep feature extraction part of this network is completely formed by self-attention operations. We increased the number of attention layers to make the FLOPs of the network similar to those before removing the connection modules. Due to the high computational complexity and small parameter count of the attention operations, the parameter count of the entire network decreases significantly. Results in Table~\ref{tab:connection} show that in the absence of connection modules, the ability of self-attention operations to extract features significantly decreased. This indicates that the connection module, which plays a role in feature conversion, is crucial for the effectiveness of the self-attention mechanism.

Next, we compare our channel-shared gate with four representative convolution blocks shown in Fig.~\ref{fig:CSG}. Two of them are from SR Transformers, including multilayer perceptron (MLP) used in classic Transformers such as SwinIR \cite{SwinIR}, and local feature extractor (LFE) used in ELAN \cite{ELAN}. The other two are the gated-Dconv feed-forward network (GDFN) from Restormer \cite{Restormer} and the vast-receptive-field attention block (VAB) from the state-of-the-art CNN-based SR method VapSR \cite{VapSR}. Table~\ref{tab:connection} shows that with comparable computational costs and parameter counts, our channel-shared gate outperforms other connection modules. 

Specifically, compared to the classic Transformer connection module MLP \cite{SwinIR} and the simple convolutional module LFE \cite{ELAN}, our channel-shared gate introduces large kernel spatial convolution and gate structure with element-wise product, achieving better results by focusing on larger and more important features. 

Compared to VAB \cite{VapSR} which only extracts spatial features in one branch, our channel-shared gate outperforms it by extracting different features in the two branches. This double-branch spatial-feature extraction structure calculates spatial attention from two different aspects; thus, it can extract a wider range of features. VAB is a degenerate case of our channel-shared gate, when the feature extraction process of one branch is an identity mapping. 

Compared to GDFN \cite{Restormer} which only computes pixel attention in one branch, our channel-shared gate can pay attention to different spatial features in both branches. It also expands the receptive field through large kernel convolution. Channel-information sharing aligns the spatial features channel-by-channel. It helps the two branches learn interrelated spatial features in each channel, and reduces the cost at the same time. Besides, the channel-shared gate is easier to train because of the normalization and activation positions, which will be discussed in detail later. Our channel-shared gate outperforms GDFN with fewer parameters and computations.

\begin{figure}
    \centering
    \includegraphics[width=.85\linewidth]{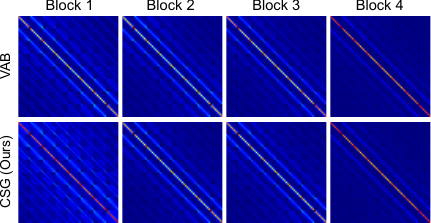}
    \vspace{-1mm}
    \caption{Comparison of self-attention maps obtained using different connection modules. Images are visualized from the second self-attention head in different blocks. Our Channel-Shared Gate (CSG) yields more diverse attention maps across different blocks.}
    \vspace{-2mm}
    \label{fig:att-map}
\end{figure}

Fig.~\ref{fig:att-map} visualizes the self-attention maps obtained using different connection modules. When using VAB \cite{VapSR}, the attention maps from Block 1 to Block 3 are basically identical, lacking diversity. When using our channel-shared gate, the attention map obtained in Block 1 differs from those in Block 2 and Block 3, which increases the diversity of self-attention.

To quantitatively verify that the channel-shared gate can increase the diversity of attention maps, we calculate the cosine distances between different attention maps in different blocks, \emph{i.e.},
\begin{equation}
    d(\boldsymbol{A}_i, \boldsymbol{A}_{i+1}) = 1 - \frac{\overrightarrow{\boldsymbol{A}}_i \cdot \overrightarrow{\boldsymbol{A}_{i+1}}}{\|\overrightarrow{\boldsymbol{A}}_i\| \|\overrightarrow{\boldsymbol{A}_{i+1}}\|},
\end{equation}
where $\boldsymbol{A}_i$ is the self-attention map in the $i$-th block, and $\overrightarrow{\boldsymbol{A}_{i}}$ is the one-dimensional vector obtained by flattening $\boldsymbol{A}_i$.
A larger cosine distance indicates a greater diversity of attention maps. For each connection module, we calculate the average cosine distance between adjacent self-attention maps across different blocks and different heads in the entire network, using all the images from Urban100 \cite{Urban100} as the test input images. As shown in Table~\ref{tab:att-diversity}, without changing the computational cost, our channel-shared gate increases the diversity of attention maps.

\begin{table}[]
	\centering
	\caption{Effects of different connection modules on attention diversity. Attention diversity means the average cosine distance between adjacent attention maps in the network. Tiny models are tested on Urban100 \cite{Urban100} for $\times$2 SR. The output image size is 1280$\times$720 when measuring FLOPs. Our channel-shared gate can increase attention distance to capture diverse relationships.} \vspace{-3pt}
  \resizebox{\columnwidth}{!}{
\begin{tabular}{c|cc|c}
\hline
Connection Module          & Params [M] & FLOPS [G] & Attention Diversity↑ \\ \hline
MLP (SwinIR \cite{SwinIR}) & 240        & 71.3      & 0.3127               \\
VAB (VapSR \cite{VapSR})   & 239        & 70.7      & 0.3523               \\
CSG (Ours)                 & 239        & 70.7      & \textbf{0.3639}      \\ \hline
\end{tabular}}\label{tab:att-diversity}
 \end{table}

Finally, the effect of channel-sharing in our channel-shared gate is tested separately. Another 1$\times$1 convolution for channel information extraction is added to it and the two 1$\times$1 convolutions are located in the two branches, respectively. The bottom two rows of Table~\ref{tab:connection} show that channel information sharing reduces the number of parameters and calculations and maintains the performance of our channel-shared gate.

\begin{figure*}
    \centering
    \includegraphics[width=.9\linewidth]{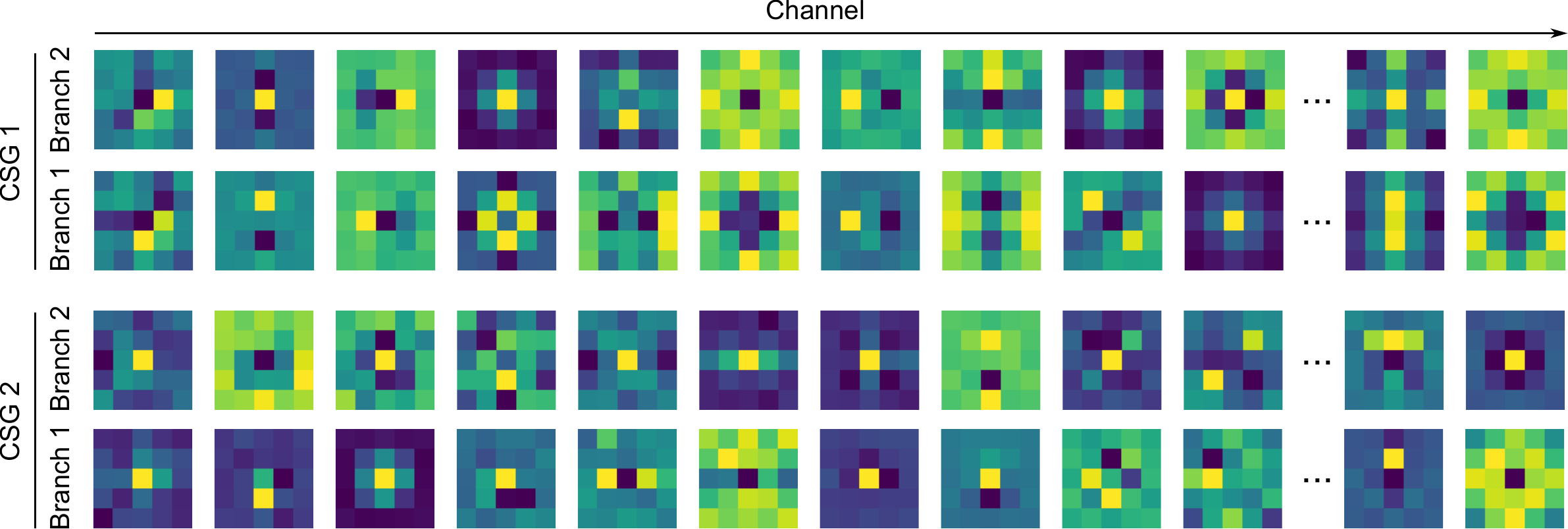}
    \vspace{-1mm}
    \caption{Learned 5$\times$5 depth-wise convolutional kernels of the two channel-shared gates (CSGs) in the first information-shared Transformer block of IST-tiny. CSG extracts different spatial features in different branches and different channels. It pays attention to different and related spatial information in the two branches.}
    \label{fig:kernel}
\end{figure*}

\begin{figure}
    \centering
    \includegraphics[width=.9\linewidth]{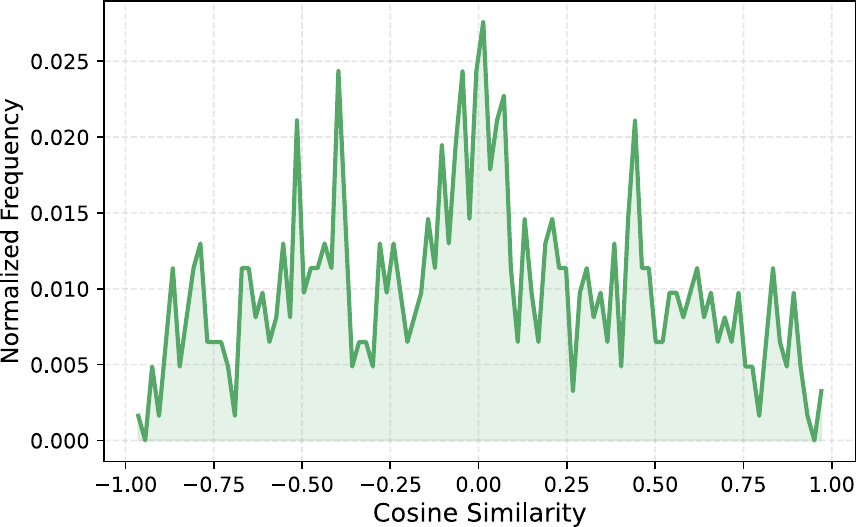}
    \vspace{-2mm}
    \caption{Cosine similarity between paired convolution kernels in our channel-shared gate. Most kernels are mutually perpendicular (with cosine similarity close to 0), which indicates that they can represent more complex non-linear mapping relationships.}
    \vspace{-2mm}
    \label{fig:cos-sim}
\end{figure}

\vspace{5pt}\noindent\textbf{Visualization of convolution kernel.}
Each of the two branches in our channel-shared gate extracts the spatial information of the feature map using a depth-wise convolution with a 5$\times$5-sized kernel. Fig.~\ref{fig:kernel} visualizes the convolution kernels learned by the two channel-shared gates in the first information-shared Transformer block of our IST-tiny. As shown in Fig.~\ref{fig:frame}, the first channel-shared gate is located at the very front of the information-shared Transformer block and is used to convert features between neighboring blocks. The second channel-shared gate is located between the two feature enhancement modules of the block and is used to convert the features between the two feature enhancement modules.  Fig.~\ref{fig:kernel} shows that in each channel-shared gate, the convolution kernel varies from channel to channel, and the two branches of the same channel are also different. This suggests that the channel-shared gate can learn different spatial features through the symmetric gate structure, and the two branches focus on different spatial information. These extracted spatial features will jointly affect the results of the nonlinear feature conversion. 

We further analyze the linear correlation between paired convolution kernels in the channel-shared gate by calculating their cosine similarities. The histogram shown in Fig.~\ref{fig:cos-sim} indicates that some kernels are correlated (at the left and right ends in Fig.~\ref{fig:cos-sim}) while more are uncorrelated (at the center of Fig.~\ref{fig:cos-sim}). This demonstrates that the channel-shared gate can automatically learn diverse non-linear mappings, including element-wise multiplication operations that are both linearly correlated and linearly uncorrelated.

\begin{figure}
    \centering
    \includegraphics[width=.85\linewidth]{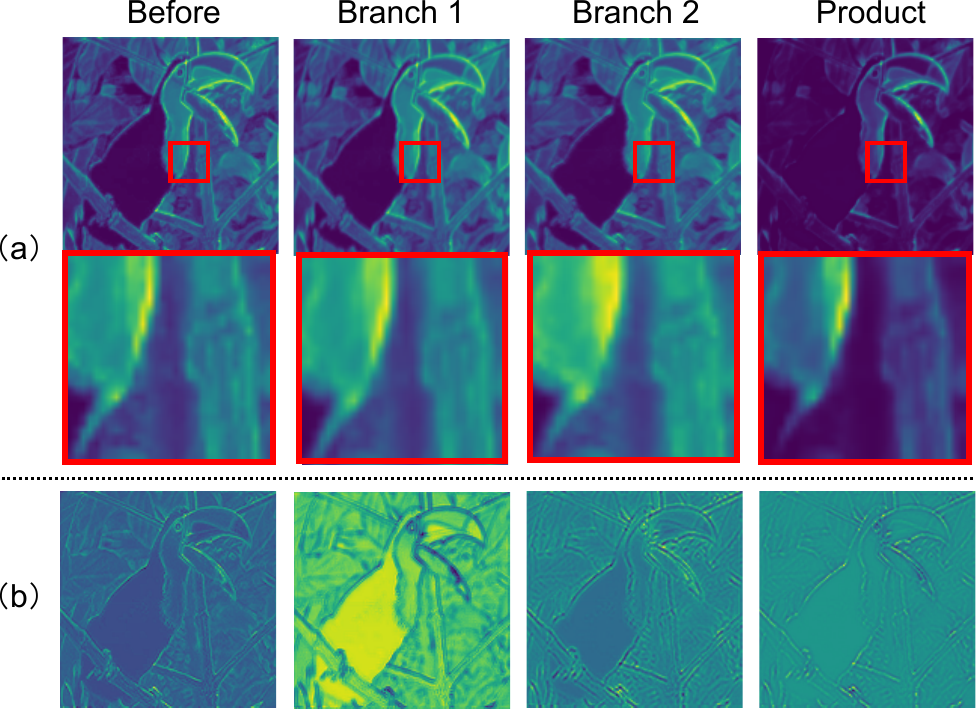}
    \vspace{-1mm}
    \caption{Visualization of features before the gate structure, after two branches of the gate, and after the element-wise product of the gate. It shows the two cases in which our channel-shared gate uses non-linear mapping to (a) enhance high-frequency details and (b) remove low-frequency areas. The input image is ``bird" from Set5 \cite{Set5}, and the feature maps are from the first channel-shared gate in our IST-tiny.}
    \vspace{-2mm}
    \label{fig:feature}
\end{figure}

\begin{figure}
    \centering
    \includegraphics[width=.95\linewidth]{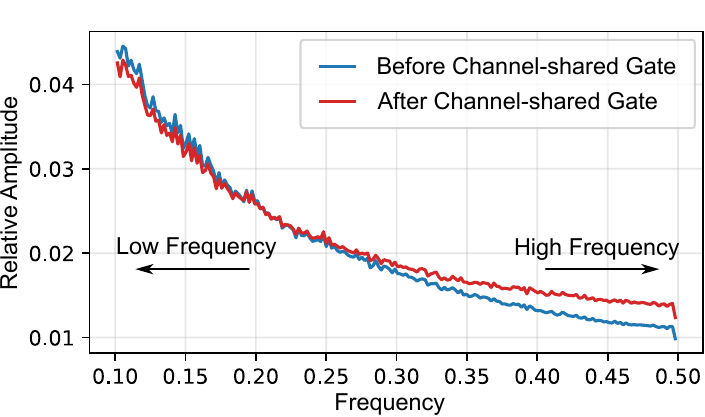}
    \vspace{-2mm}
    \caption{Quantitative analysis on frequency changes before and after our channel-shared gate. The data is derived from the feature maps before and after the third channel-shared gate of IST-tiny $\times$2 SR model, with the input image from Urban100 dataset \cite{Urban100}. Our channel-shared gate increases high-frequency information required for super-resolution.}
    \vspace{-2mm}
    \label{fig:freq}
\end{figure}

\vspace{5pt}\noindent\textbf{Visualization of feature conversion.}
Our channel-shared gate provides high-order nonlinear mapping for feature conversion between self-attention operations.  Fig.~\ref{fig:feature} shows two representative cases of feature conversion. In Fig.~\ref{fig:feature}(a), the spatial features extracted by the two branches are similar but slightly different. The element-wise product enhances the locations that are significant in both feature maps, obtaining an enhanced feature with significant edge information. In Fig.~\ref{fig:feature}(b), the two branches produce highly different feature maps with low-frequency color blocks (\emph{e.g.}, the bird's body), and the color blocks are filtered out by the product, leaving only the high-frequency texture details that are important to SR tasks. As shown in Fig.~\ref{fig:freq}, after passing through the channel-shared gate, the high-frequency information in the feature map increases significantly, which is conducive to restoring the high-frequency details of the image.

\begin{table*}[t]
	\centering
	\caption{Effects of activations and normalizations used before, in (one branch of the gate), and after the gates. Params and FLOPs are the same values for all the cases, respectively.} \vspace{-3pt}
  \resizebox{\textwidth}{!}{
\begin{tabular}{c|ccc|c|c|c|c|c}
\hline
\multirow{2}{*}{Row}                           & \multicolumn{3}{c|}{Activations and Normalizations} & Set5 \cite{Set5} & Set14 \cite{Set14} & BSD100 \cite{BSD100} & Urban100 \cite{Urban100} & Manga109 \cite{Manga109} \\
                                                & Before Gates & In Gates  & After Gates  & PSNR/SSIM                         & PSNR/SSIM                           & PSNR/SSIM                             & PSNR/SSIM                                 & PSNR/SSIM                                 \\ \hline
1                                               & GELU          & None                 & None         & NaN/NaN                           & NaN/NaN                             & NaN/NaN                               & NaN/NaN                                   & NaN/NaN                                   \\
2 (Restormer \cite{Restormer}) & LayerNorm     & GELU                 & None         & 38.14/0.9612 & 33.87/0.9204 & 32.28/0.9012 & 32.48/0.9318 & 39.11/{\ul 0.9782} \\
3                                               & None          & GELU                 & LayerNorm    & {\ul 38.18}/{\ul 0.9613} & {\ul 33.96}/{\ul 0.9210} & {\ul 32.32}/{\ul 0.9016} & {\ul 32.66}/{\ul 0.9331} & {\ul 39.22}/\textbf{0.9786} \\
4 (Ours)                                        & GELU          & None                 & LayerNorm    & \textbf{38.20}/\textbf{0.9614} & \textbf{33.99}/\textbf{0.9216} & \textbf{32.33}/\textbf{0.9018} & \textbf{32.70}/\textbf{0.9337} & \textbf{39.29}/\textbf{0.9786} \\ \hline
\end{tabular}}\label{tab:act}
 \end{table*}

\begin{table*}[]
	\centering
	\caption{Effects of different embedding methods with different window and patch sizes. Params and FLOPs indicate the whole $\times$2 SR network's model size and computational cost here.} \vspace{-3pt}
  \resizebox{\textwidth}{!}{
\begin{tabular}{c|cc|c|c|c|c|c}
\hline
\multirow{2}{*}{Size Diversity} & Params  & FLOPs   & Set5 \cite{Set5} & Set14 \cite{Set14} & BSD100 \cite{BSD100} & Urban100 \cite{Urban100} & Manga109 \cite{Manga109} \\
                                & {[}K{]} & {[}G{]} & PSNR/SSIM                         & PSNR/SSIM                           & PSNR/SSIM                             & PSNR/SSIM                                 & PSNR/SSIM                                 \\ \hline
None (SwinIR \cite{SwinIR})                   & \textbf{239} & \textbf{70.7} & 37.99/0.9607 & 33.60/0.9179 & 32.19/0.8999 & 31.94/0.9271 & 38.70/0.9774 \\
Window (ELAN \cite{ELAN})                   & \textbf{239} & \textbf{70.7} & {\ul 38.05}/{\ul 0.9610} & {\ul 33.69}/{\ul 0.9189} & {\ul 32.22}/{\ul 0.9004} & {\ul 32.16}/{\ul 0.9291} & {\ul 38.86}/{\ul 0.9778} \\
Window + Patch (Ours)           & \textbf{239} & \textbf{70.7} & \textbf{38.20}/\textbf{0.9614} & \textbf{33.99}/\textbf{0.9216} & \textbf{32.33}/\textbf{0.9018} & \textbf{32.70}/\textbf{0.9337} & \textbf{39.29}/\textbf{0.9786} \\ \hline
\end{tabular}}\label{tab:size}
 \end{table*}

\begin{table*}[]
	\centering
	\caption{Effect of different hyperparameters of our spatial-shared embedding. PSNR and SSIM results are for $\times$2 SR on the Urban100 dataset \cite{Urban100}. The output image size is 1280$\times$720 when measuring FLOPs.} \vspace{-3pt}
  \resizebox{.9\textwidth}{!}{
\begin{tabular}{c|ccc|cc|cc}
\hline
Model           & $C_i$               & $S_i$               & $P_i$         & Params [K] & FLOPs [G] & PSNR $\uparrow$ & SSIM $\uparrow$ \\ \hline
IST-tiny-v2     & [20,20,20]          & [8,8,8]             & [1,1,1]       & 239        & 70.7      & 31.94           & 0.9271          \\
IST-tiny-v3     & [20,20,20]          & [4,8,16]            & [1,1,1]       & 239        & 70.7      & 32.16           & 0.9291          \\
IST-tiny-v4     & [10,10,10,10,10,10] & [4,8,16,4,8,16]     & [1,1,1,1,1,1] & 239        & 70.7      & 32.14           & 0.9292          \\
IST-tiny-v5     & [10,10,10,10,10,10] & [16,16,16,16,16,16] & [4,2,1,4,2,1] & 239        & 70.7      & 32.66           & 0.9332          \\
IST-tiny-v6     & [10,10,10,10,10,10] & [4,8,16,16,16,16]   & [2,4,8,8,8,8] & 239        & 55.4      & 32.17           & 0.9291          \\
IST-tiny (Ours) & [10,10,10,10,10,10] & [4,8,16,16,16,16]   & [1,1,1,4,2,1] & 239        & 70.7      & \textbf{32.70}  & \textbf{0.9337} \\ \hline
\end{tabular}}\label{tab:embedding}
 \end{table*}

 \begin{table}[]
	\centering
	\caption{Results of efficient Transformers on image denoising and image deblurring tasks. The input image size is 640$\times$360 when measuring FLOPs.} \vspace{-3pt}
    \setlength{\tabcolsep}{2pt}
  \resizebox{\columnwidth}{!}{
\begin{tabular}{c|cc|cc|cc}
\hline
\multirow{2}{*}{Method}        & \multirow{2}{*}{Params [K]} & \multirow{2}{*}{FLOPs [G]} & \multicolumn{2}{c|}{Denoising \cite{Urban100}} & \multicolumn{2}{c}{Deblurring \cite{DPDD}} \\
                               &                             &                            & PSNR $\uparrow$        & SSIM $\uparrow$       & PSNR $\uparrow$      & SSIM $\uparrow$     \\ \hline
DLGSANet-light \cite{DLGSANet} & 745 & 170.2 & {\ul 30.05} & {\ul 0.8807} & 25.47 & 0.7729 \\
ELAN-light \cite{ELAN}         & {\ul 582} & {\ul 168.4} & 29.63 & 0.8676 & {\ul 25.88} & {\ul 0.7815} \\
IST-light (Ours)               & \textbf{581} & \textbf{165.5} & \textbf{30.13} & \textbf{0.8811} & \textbf{26.41} & \textbf{0.8060} \\ \hline
\end{tabular}}\label{tab:other-tasks}
\vspace{-2mm}
 \end{table}

Note that in both cases of Fig.~\ref{fig:feature} the enhancement and removal of the features are achieved by a product of the results of the two branches, rather than by a linear convolution operation. This suggests that the channel-shared gate as a connection module in the Transformer can provide more complex nonlinear operations, which is difficult in SwinIR \cite{SwinIR} and ELAN \cite{ELAN} without gate structures. In addition, the two branches of our channel-shared gate are structured identically and neither of them is restricted, which makes it focus on different spatial information in the two branches and fuse them with the product. Compared to modules that restrict one of the branches to the attention and the other to the original features (\emph{e.g.}, channel attention in RCAN \cite{RCAN}, pixel attention in VapSR \cite{VapSR}, and the gate in Restormer \cite{Restormer}), the channel-shared gate has more freedom in feature representation and can convert more kinds of features.

\vspace{5pt}\noindent\textbf{Effects of activations and normalizations.}
In our channel-shared gate, there is an activation function GELU \cite{GELU} before the gate structure, and a layer normalization \cite{LN} for stable training after the gate structure. In the gated DConv feed-forward network of Restormer \cite{Restormer}, GELU is on one branch of the gate structure, while the layer normalization is before the gate structure. GELU and layer normalization are removed or repositioned to explore the effects of activation functions and normalization operations in our channel-shared gate. Results are shown in Table~\ref{tab:act}.

\begin{figure*}
    \centering
    \includegraphics[width=.85\linewidth]{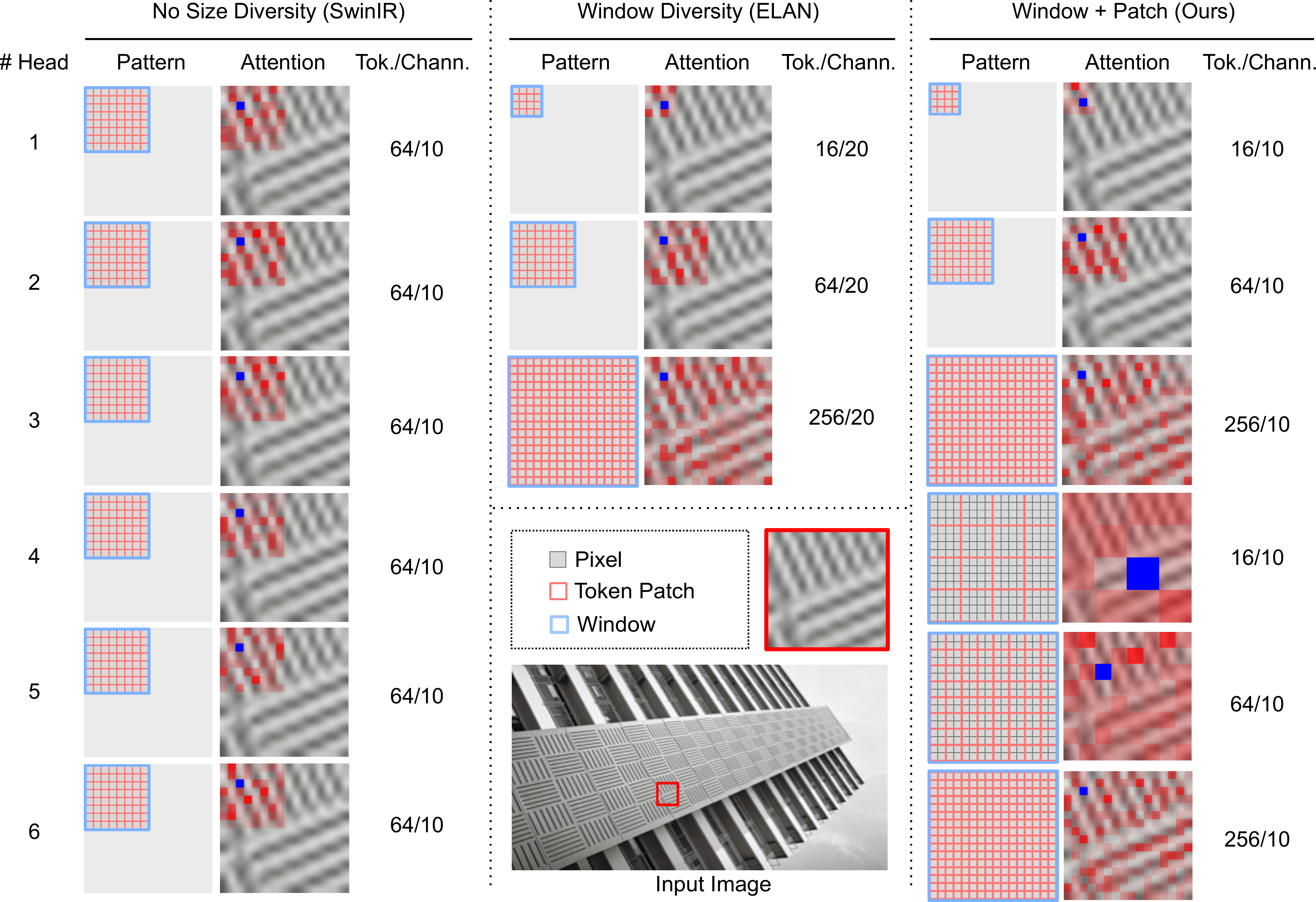}
    \vspace{-2mm}
    \caption{Visualization of different embedding methods. From left to right: embedding method with the same window and patch sizes in the six heads of SwinIR \cite{SwinIR}, embedding method with different window sizes in the three heads of ELAN \cite{ELAN}, and our spatial-shared embedding with different window and patch sizes in the six heads. Our spatial-shared embedding increases the receptive field of the windows and establishes long-range dependencies between multi-scale patches. The efficiency comparison of the three embedding methods is shown in Table~\ref{tab:size}. In the attention visualizations, the blue and red squares represent patches in a window, and darker red patches are more relevant to the blue patch. ``Tok." means the token number in a window, and ``Chann." means the channel number of a pixel. The input image is img092 from Urban100 \cite{Urban100} and is cropped to a size of 16$\times$16.}
    \label{fig:atten}
    \vspace{-4mm}
\end{figure*}

First, layer normalization is essential for stable training. Without it, the element-wise product amplifies feature magnitudes, causing numerical overflow and NaN outputs after several iterations (Row 1 of Table~\ref{tab:act}). Removing normalization therefore causes training failure in this ablation. Normalization before or after the gate controls the feature scale and stabilizes training (Rows 2--4). We retain layer normalization after the residual addition in our final design.

Next, the order of normalization and gate is discussed. In previous Transformers like SwinIR \cite{SwinIR} and Restormer \cite{Restormer}, layer normalization is placed before the connection module, which continues the structural order of normalization, feed-forward network, normalization, and attention operations in the classic Transformer. In gated connection modules, element-wise products can change feature magnitudes and affect subsequent processing. Therefore, we choose to directly normalize the distribution of feature maps by placing layer normalization after the gate, as shown in Fig.~\ref{fig:frame}. Rows 2 and 3 of Table~\ref{tab:act} show that placing layer normalization after the gate has a better performance.

Finally, we discuss the impact of the GELU \cite{GELU} position on performance. In a convolutional module with two branches and a multiplication operation (such as channel attention in RCAN \cite{RCAN}, pixel attention in VapSR \cite{VapSR}, and gate in Restormer \cite{Restormer}), one of the branches is usually considered to be calculating the attention of the input feature map. The branch output is multiplied by the other branch. GELU attenuates negative activations in one branch but does not enforce nonnegative attention weights. The results of Rows 3 and 4 in Table~\ref{tab:act} show that not restricting the two branches in the gate at all is still effective. This indicates that the effectiveness of the gate mechanism may be mainly due to the introduction of higher-order multiplication operations, rather than the presence of attention mechanisms. In our channel-shared gate, both branches have equal status.

 \subsection{Discussion on Spatial-Shared Embedding} 
The embedding operations encode the image information within the window into multiple tokens, and different embedding methods can change the way that self-attention mechanisms process image information. Our spatial-shared embedding is visualized and compared with two existing embedding methods. One is the pixel embedding used in SwinIR \cite{SwinIR}, which uses the same window size in each self-attention head. The other embedding method is the multi-scale-window embedding used in ELAN, which also embeds each pixel as a token, but uses different window sizes in each attention head. Our spatial-shared embedding converts patches of different sizes into a token in different heads and uses different window sizes. It increases the diversity of embedded features and reduces the computational complexity of subsequent self-attention operations. We visualize the embedding methods in Fig.~\ref{fig:atten} and test their performances and efficiencies in Table~\ref{tab:size}. Finally, we give a hyperparameter analysis.

\vspace{5pt}\noindent\textbf{Visualization of feature diversity.} 
Embedding patterns and corresponding attentions of the three embedding methods are visualized in Fig.~\ref{fig:atten}.  Compared to SwinIR \cite{SwinIR} which uses windows of the same size for each head, we use windows in different sizes to model the correlation between pixels of different distances. Compared to ELAN \cite{ELAN} with only one head of size 16, we have three additional heads (Heads 4, 5, and 6) of size 16, which expand the receptive field and allow for the utilization of more information from distant pixels. By embedding multi-sized patches into a token, our spatial-shared embedding can capture relationships between multi-scale patches. Compared to SwinIR and ELAN which only embed single pixels, we additionally embed patches with sizes 4$\times$4 and 2$\times$2 in Heads 4 and 5, which allows subsequent self-attention operations to consider relationships between small patches.

\begin{figure}
    \centering
    \includegraphics[width=.85\linewidth]{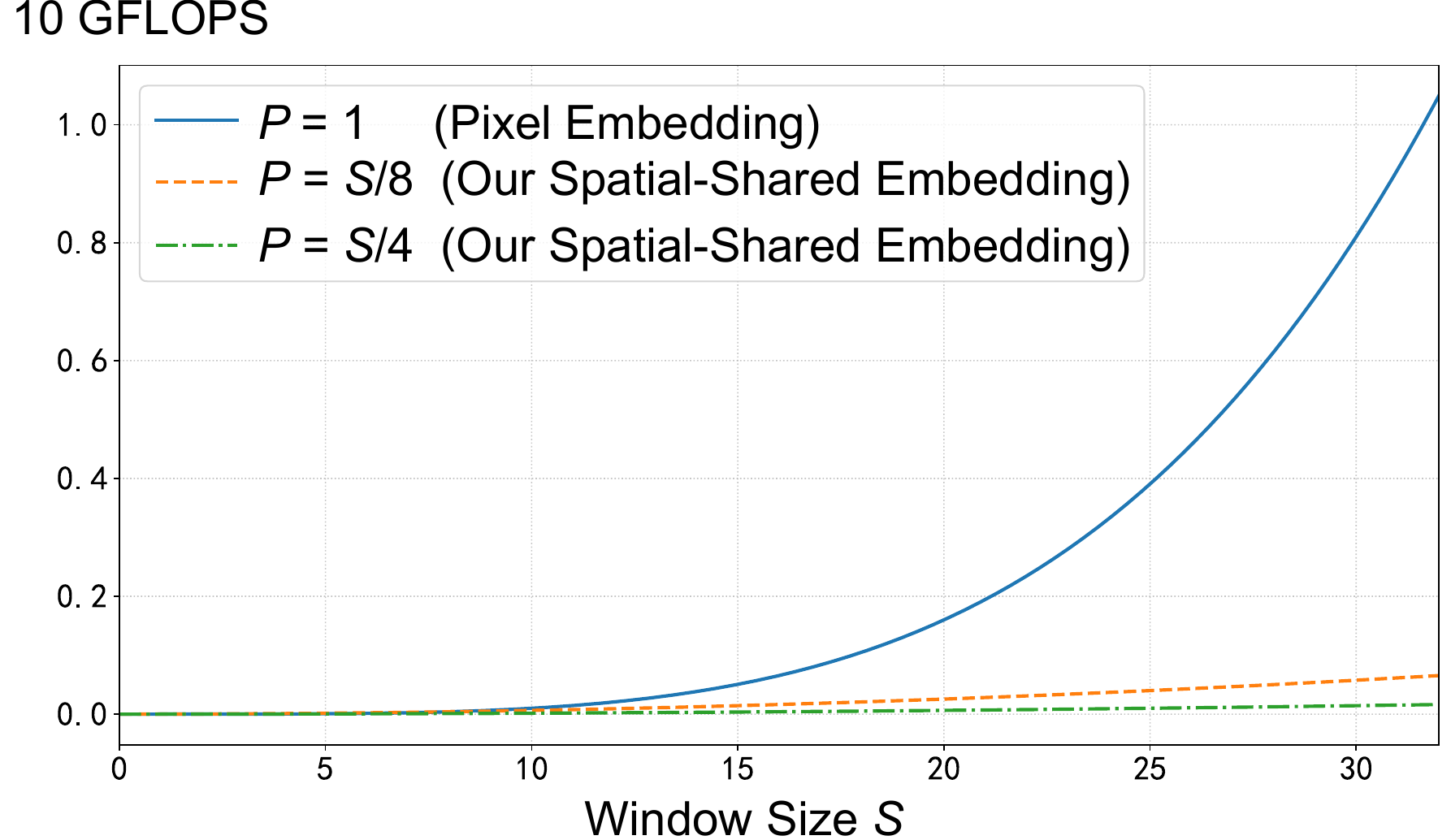}
    \vspace{-1mm}
    \caption{Comparison of computational costs corresponding to different embedding strategies. The number of input feature channels is fixed at 10. $P$ means the patch size that will be embedded into one token. $S$ means the window size. Our spatial-shared embedding significantly reduces the computational cost when using large window sizes.}
    \vspace{-2mm}
    \label{fig:flops-curve}
\end{figure}

\vspace{5pt}\noindent\textbf{Effectiveness and efficiency.} 
We replace our spatial-shared embedding in our IST-tiny with two other embedding methods, as shown in Fig.~\ref{fig:atten}, to compare the effects of various embedding methods. As shown in Table~\ref{tab:size}, our spatial-shared embedding outperforms existing embedding methods with similar Params and FLOPs. Spatial-shared embedding reduces the number of tokens in the window by sharing spatial information of different pixels in a patch, which reduces the computational complexity of two matrix multiplications in the self-attention operations. As shown in Fig.~\ref{fig:atten}, Heads 1 and 4 both have 16 tokens, but their token dimensions are 10 and 160, respectively; their attention costs therefore differ. Heads 2 and 5 similarly have equal token counts but different token dimensions. Only Heads 3 and 6 have identical window, patch, and channel settings. In summary, spatial-shared embedding can reduce the computations of self-attention operations in large windows to achieve higher efficiency. As shown in Fig.~\ref{fig:flops-curve}, the attention cost scales as $O(S^4C/P^2)$, where $S$ and $P$ denote the window and patch sizes. With fixed $C$ and $P$ proportional to $S$, this becomes $O(S^2)$. From another perspective, with the same overall computations of all the heads, it can increase feature diversity and expand the receptive field. 

\vspace{5pt}\noindent\textbf{Hyperparameter analysis.} 
We change the number of network channels ($C_i$), window sizes ($S_i$), and patch sizes to be embedded into a token ($P_i$) to verify their impact on the overall performance of the network. Note that our embedding method only modifies the calculation process of self-attention, which includes matrix multiplications between $K$, $Q$, and $V$ as well as the softmax operation. These processes do not involve parameters that need to be learned; therefore, our embedding method does not affect the number of network parameters.

Table~\ref{tab:embedding} shows that multi-scale windows capture correlations at different distances, raising PSNR from 31.94 dB (IST-tiny-v2) to 32.16 dB (IST-tiny-v3). More heads with fewer channels per head yield 32.14 dB (IST-tiny-v4), so increasing the head number alone does not guarantee a gain. Multi-scale patches in IST-tiny-v5 capture patch-level relationships and yield 32.66 dB. Our IST-tiny combines more window--patch scales and reaches 32.70 dB.

For practical tuning, start from our IST-tiny settings in Table~\ref{tab:embedding}. First select multi-scale windows, then adjust patch sizes to the computation budget while retaining pixel-level heads for fine details, and finally tune head numbers and channel allocation. Each $P_i$ must divide $S_i$ and satisfy $P_i\leq S_i/2$ to retain at least four tokens per window; head channels must sum to the feature-channel dimension, and window partitioning requires compatible feature-map dimensions or padding. Incompatible settings prevent valid reshaping. Since attention computation scales as $S_i^4C_i/P_i^2$, enlarging windows without adjusting patches sharply increases computation and attention-map memory. Excessively coarse patches reduce spatial token granularity. IST-tiny-v6 lowers FLOPs from 70.7 G to 55.4 G but reduces PSNR from 32.70 dB to 32.17 dB. These trade-offs guide selection under the target resource budget.


\begin{figure}
    \centering
    \includegraphics[width=.95\linewidth]{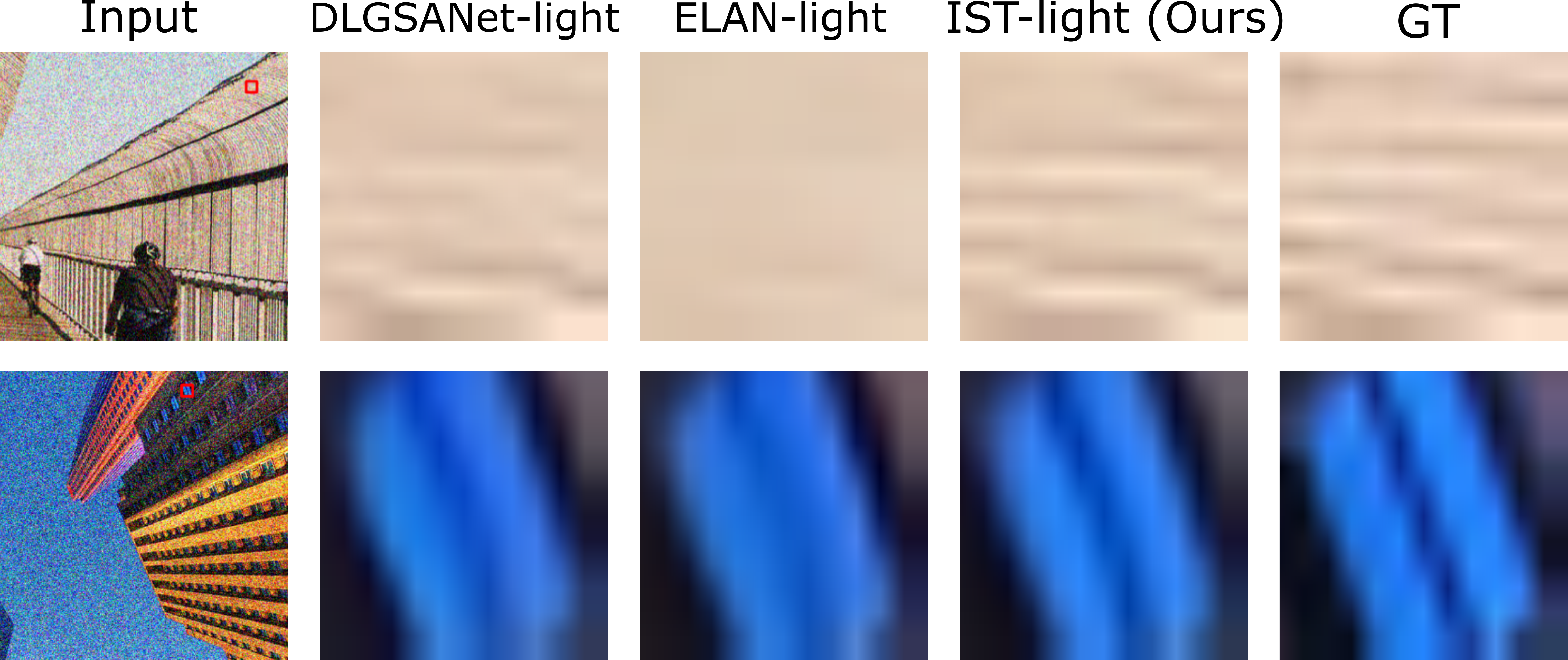}
    \vspace{-1mm}
    \caption{Image denoising results on Urban100 dataset \cite{Urban100}.}
    \vspace{-4mm}
    \label{fig:denoise}
\end{figure}

\subsection{Results on More Restoration Tasks}
We extend our method to image denoising and image deblurring tasks to further demonstrate its efficiency.


\vspace{5pt}\noindent\textbf{Image denoising.} 
We follow SwinIR to add Gaussian noise with a standard deviation of 50 to natural images to verify the denoising performance of different methods. The training set is DIV2K, and the test set is Urban100 \cite{Urban100}. The comparative methods include efficient Transformers DLGSANet-light \cite{DLGSANet} and ELAN-light \cite{ELAN}. DLGSANet-light is a strong Transformer baseline for lightweight SR, while ELAN-light is the method most similar to our overall network architecture. The results in Table~\ref{tab:other-tasks} and Fig.~\ref{fig:denoise} show that our IST-light achieves better denoising performance with lower or similar computational complexity.

\begin{figure}
    \centering
    \includegraphics[width=.95\linewidth]{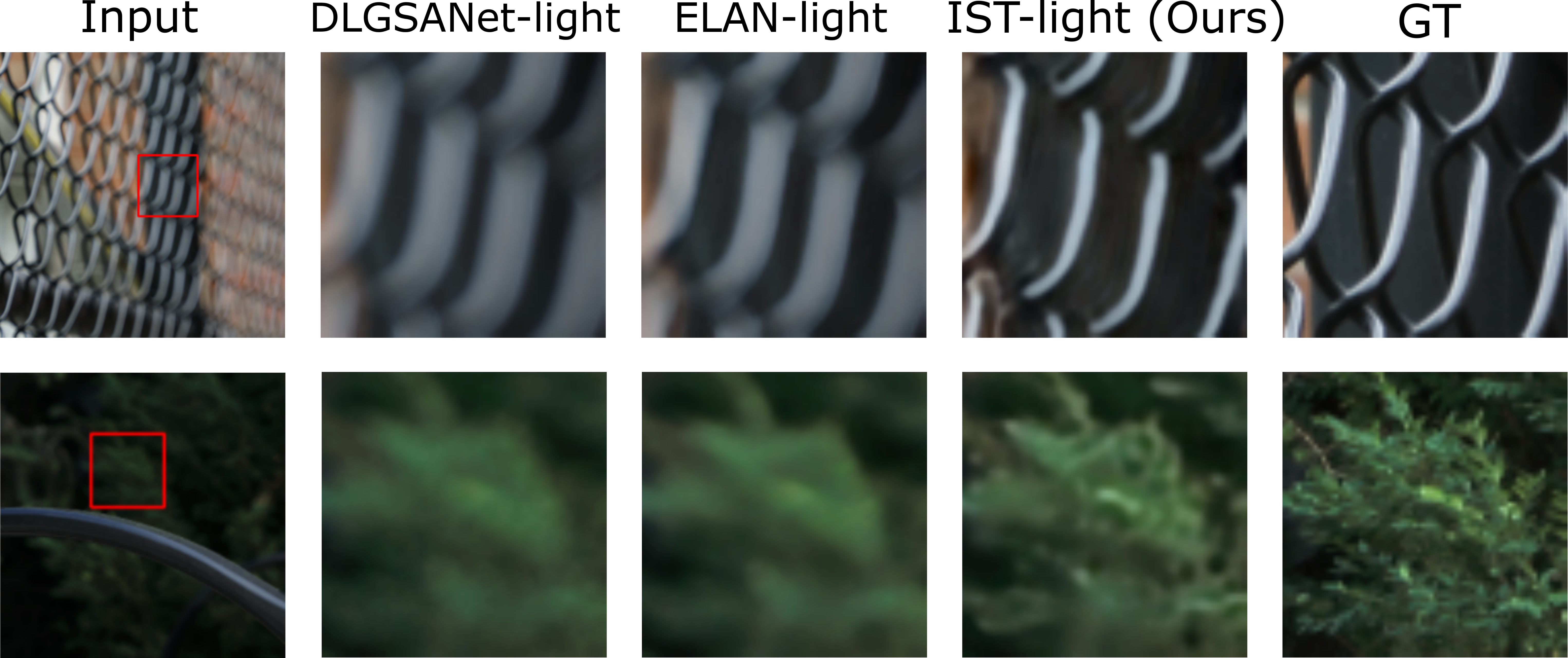}
    \vspace{-1mm}
    \caption{Image deblurring results on DPDD dataset \cite{DPDD}.}
    \vspace{-2mm}
    \label{fig:deblur}
\end{figure}

\vspace{5pt}\noindent\textbf{Image deburring.}
We follow previous deblurring methods \cite{DPDD,diffDeblur} to train and test different efficient Transformers on the deblurring dataset DPDD \cite{DPDD}. The input images and ground truths of DPDD are captured through real-world photography, which can be used to verify the deblurring effect in practical applications. The comparative methods include efficient Transformers DLGSANet-light \cite{DLGSANet} and ELAN-light \cite{ELAN}. DLGSANet-light is a strong Transformer baseline for lightweight SR, while ELAN-light is the method most similar to our overall network architecture. The results in Table~\ref{tab:other-tasks} and Fig.~\ref{fig:deblur} show that our IST-light achieves better deblurring performance with lower or similar computational complexity.

\section{Conclusion} \label{sec:conc}
In this paper, we design an efficient Transformer architecture for single-image super-resolution by sharing channel and spatial information. We present the channel-shared gate to enhance the efficiency of feature conversion between self-attention operations, and present spatial-shared embedding to enhance the efficiency of feature embedding in self-attention operations. Quantitative comparisons and visual results on the five frequently used benchmarks show that with the proposed network designs, our information-shared Transformer outperforms state-of-the-art methods in different model sizes. Analytical experiments and results on other restoration tasks also demonstrate their effectiveness in developing feature diversity and removing redundant computational complexity. 

In this work, we show the efficiency of channel and spatial information sharing in the SR Transformer. It reduces unnecessary computational complexity and ensures the network's efficiency. More information-sharing mechanisms are worth further exploration in future work. For example, sharing or reusing the query matrix $\boldsymbol{Q}$, the key matrix $\boldsymbol{K}$, and the value matrix $\boldsymbol{V}$ in different self-attention heads and Transformer blocks may reduce redundant information representation in self-attention operations. In addition to designing networks with theoretically more efficient structures, it is necessary to combine other technologies, such as quantization, pruning, and hardware-aware implementations such as CUDA kernels, to improve the running speed of the network on actual computing devices. In future work, we will also explore the application of our efficient Transformers in image fusion \cite{FCDFusion} and high-level vision \cite{Trim-SOD} tasks.




 
%

\bibliographystyle{IEEEtran}

\bibliography{refs}

@inproceedings{SRCNN,
  year={2014},
  pages={184--199},
  booktitle={Proc. Eur. Conf. Comput. Vis.},
  author={Dong, Chao and Loy, Chen Change and He, Kaiming and Tang, Xiaoou},
  title={Learning a deep convolutional network for image super-resolution},
  doi={10.1007/978-3-319-10593-2_13},
}

@inproceedings{SRGAN,
  year={2017},
  pages={4681--4690},
  booktitle={Proc. IEEE Conf. Comput. Vis. Pattern Recog.},
  author={Ledig, Christian and Theis, Lucas and Husz{\'a}r, Ferenc and Caballero, Jose and Cunningham, Andrew and Acosta, Alejandro and Aitken, Andrew and Tejani, Alykhan and Totz, Johannes and Wang, Zehan and others},
  title={Photo-realistic single image super-resolution using a generative adversarial network},
  doi={10.1109/cvpr.2017.19},
}

@inproceedings{EDSR,
  year={2017},
  pages={136--144},
  booktitle={Proc. IEEE Conf. Comput. Vis. Pattern Recog. Workshops},
  author={Lim, Bee and Son, Sanghyun and Kim, Heewon and Nah, Seungjun and Lee, Kyoung Mu},
  title={Enhanced deep residual networks for single image super-resolution},
  doi={10.1109/cvprw.2017.151},
}

@inproceedings{RCAN,
  year={2018},
  pages={294--310},
  booktitle={Proc. Eur. Conf. Comput. Vis.},
  author={Zhang, Yulun and Li, Kunpeng and Li, Kai and Wang, Lichen and Zhong, Bineng and Fu, Yun},
  title={Image super-resolution using very deep residual channel attention networks},
  doi={10.1007/978-3-030-01234-2_18},
}

@inproceedings{RFDN,
  year={2020},
  pages={41--55},
  booktitle={Proc. Eur. Conf. Comput. Vis. Workshops},
  author={Liu, Jie and Tang, Jie and Wu, Gangshan},
  title={Residual feature distillation network for lightweight image super-resolution},
  doi={10.1007/978-3-030-67070-2_2},
}

@inproceedings{BSRN,
  year={2022},
  pages={833--843},
  booktitle={Proc. IEEE Conf. Comput. Vis. Pattern Recog. Workshops},
  author={Li, Zheyuan and Liu, Yingqi and Chen, Xiangyu and Cai, Haoming and Gu, Jinjin and Qiao, Yu and Dong, Chao},
  title={Blueprint separable residual network for efficient image super-resolution},
  doi={10.1109/cvprw56347.2022.00099},
}

@inproceedings{SAN,
  year={2019},
  pages={11065--11074},
  booktitle={Proc. IEEE Conf. Comput. Vis. Pattern Recog.},
  author={Dai, Tao and Cai, Jianrui and Zhang, Yongbing and Xia, Shu-Tao and Zhang, Lei},
  title={Second-order attention network for single image super-resolution},
  doi={10.1109/cvpr.2019.01132},
}

@inproceedings{TTSR,
  year={2020},
  pages={5791--5800},
  booktitle={Proc. IEEE Conf. Comput. Vis. Pattern Recog.},
  author={Yang, Fuzhi and Yang, Huan and Fu, Jianlong and Lu, Hongtao and Guo, Baining},
  title={Learning texture transformer network for image super-resolution},
  doi={10.1109/cvpr42600.2020.00583},
}

@inproceedings{SwinIR,
  year={2021},
  pages={1833--1844},
  booktitle={Proc. IEEE Int. Conf. Comput. Vis. Workshops},
  author={Liang, Jingyun and Cao, Jiezhang and Sun, Guolei and Zhang, Kai and Van Gool, Luc and Timofte, Radu},
  title={{SwinIR}: Image restoration using {Swin} transformer},
  doi={10.1109/iccvw54120.2021.00210},
}

@inproceedings{ELAN,
  year={2022},
  pages={649--667},
  booktitle={Proc. Eur. Conf. Comput. Vis.},
  author={Zhang, Xindong and Zeng, Hui and Guo, Shi and Zhang, Lei},
  title={Efficient long-range attention network for image super-resolution},
  doi={10.1007/978-3-031-19790-1_39},
}

@inproceedings{VapSR,
  year={2023},
  pages={256--272},
  booktitle={Proc. Eur. Conf. Comput. Vis. Workshops},
  author={Zhou, Lin and Cai, Haoming and Gu, Jinjin and Li, Zheyuan and Liu, Yingqi and Chen, Xiangyu and Qiao, Yu and Dong, Chao},
  title={Efficient image super-resolution using vast-receptive-field attention},
  doi={10.1007/978-3-031-25063-7_16},
}

@inproceedings{RDN,
  year={2018},
  pages={2472--2481},
  booktitle={Proc. IEEE Conf. Comput. Vis. Pattern Recog.},
  author={Zhang, Yulun and Tian, Yapeng and Kong, Yu and Zhong, Bineng and Fu, Yun},
  title={Residual dense network for image super-resolution},
  doi={10.1109/cvpr.2018.00262},
}

@inproceedings{Set5,
  booktitle={Proc. Brit. Mach. Vis. Conf.},
  year={2012},
  author={Bevilacqua, Marco and Roumy, Aline and Guillemot, Christine and Alberi-Morel, Marie Line},
  title={Low-complexity single-image super-resolution based on nonnegative neighbor embedding},
  doi={10.5244/c.26.135},
  pages={135.1--135.10},
}

@inproceedings{Set14,
  year={2012},
  pages={711--730},
  booktitle={Proc. Int. Conf. Curves Surf.},
  author={Zeyde, Roman and Elad, Michael and Protter, Matan},
  title={On single image scale-up using sparse-representations},
  doi={10.1007/978-3-642-27413-8_47},
}

@inproceedings{BSD100,
  year={2001},
  pages={416--423},
  booktitle={Proc. IEEE Int. Conf. Comput. Vis.},
  author={Martin, David and Fowlkes, Charless and Tal, Doron and Malik, Jitendra},
  title={A database of human segmented natural images and its application to evaluating segmentation algorithms and measuring ecological statistics},
  doi={10.1109/iccv.2001.937655},
}

@inproceedings{Urban100,
  year={2015},
  pages={5197--5206},
  booktitle={Proc. IEEE Conf. Comput. Vis. Pattern Recog.},
  author={Huang, Jia-Bin and Singh, Abhishek and Ahuja, Narendra},
  title={Single image super-resolution from transformed self-exemplars},
  doi={10.1109/cvpr.2015.7299156},
}

@article{Manga109,
  year={2017},
  pages={21811--21838},
  author={Matsui, Yusuke and Ito, Kota and Aramaki, Yuji and Fujimoto, Azuma and Ogawa, Toru and Yamasaki, Toshihiko and Aizawa, Kiyoharu},
  title={Sketch-based Manga Retrieval Using {Manga109} Dataset},
  journal={Multimedia Tools Appl.},
  volume={76},
  number={20},
  doi={10.1007/s11042-016-4020-z},
}

@inproceedings{DIV2K,
  year={2017},
  pages={126--135},
  booktitle={Proc. IEEE Conf. Comput. Vis. Pattern Recog. Workshops},
  author={Agustsson, Eirikur and Timofte, Radu},
  title={{NTIRE} 2017 Challenge on Single Image Super-Resolution: Dataset and Study},
  doi={10.1109/CVPRW.2017.150},
}

@misc{F2K,
  year={2017},
  author={Lim, Bee and Son, Sanghyun and Kim, Heewon and Nah, Seungjun and Lee, Kyoung Mu},
  title={{Flickr2K} Dataset},
  howpublished={[Online]. Available: \url{https://github.com/LimBee/NTIRE2017}},
}

@article{SSIM,
  year={2004},
  pages={600--612},
  number={4},
  volume={13},
  journal={IEEE Trans. Image Process.},
  author={Wang, Zhou and Bovik, Alan C and Sheikh, Hamid R and Simoncelli, Eero P},
  title={Image quality assessment: from error visibility to structural similarity},
  doi={10.1109/tip.2003.819861},
}

@inproceedings{RLFN,
  year={2022},
  pages={766--776},
  booktitle={Proc. IEEE Conf. Comput. Vis. Pattern Recog. Workshops},
  author={Kong, Fangyuan and Li, Mingxi and Liu, Songwei and Liu, Ding and He, Jingwen and Bai, Yang and Chen, Fangmin and Fu, Lean},
  title={Residual local feature network for efficient super-resolution},
  doi={10.1109/cvprw56347.2022.00092},
}

@inproceedings{IGNN,
  year={2020},
  pages={3499--3509},
  volume={33},
  author={Zhou, Shangchen and Zhang, Jiawei and Zuo, Wangmeng and Loy, Chen Change},
  title={Cross-scale internal graph neural network for image super-resolution},
  booktitle={Proc. Adv. Neural Inform. Process. Syst.},
}

@inproceedings{NLRN,
  year={2018},
  volume={31},
  author={Liu, Ding and Wen, Bihan and Fan, Yuchen and Loy, Chen Change and Huang, Thomas S},
  title={Non-local recurrent network for image restoration},
  booktitle={Proc. Adv. Neural Inform. Process. Syst.},
  pages={1680--1689},
}

@inproceedings{SwinT,
  year={2021},
  pages={10012--10022},
  booktitle={Proc. IEEE Int. Conf. Comput. Vis.},
  author={Liu, Ze and Lin, Yutong and Cao, Yue and Hu, Han and Wei, Yixuan and Zhang, Zheng and Lin, Stephen and Guo, Baining},
  title={{Swin} transformer: Hierarchical vision transformer using shifted windows},
  doi={10.1109/iccv48922.2021.00986},
}

@inproceedings{CAT-R,
  year={2022},
  author={Chen, Zheng and Zhang, Yulun and Gu, Jinjin and Zhang, Yongbing and Kong, Linghe and Yuan, Xin},
  title={Cross Aggregation Transformer for Image Restoration},
  doi={10.52202/068431-1847},
  booktitle={Proc. Adv. Neural Inform. Process. Syst.},
  volume={35},
  pages={25478--25490},
}

@inproceedings{Adam,
  doi={10.48550/arXiv.1412.6980},
  title={Adam: A method for stochastic optimization},
  author={Kingma, Diederik P and Ba, Jimmy},
  year={2015},
  booktitle={Proc. Int. Conf. Learn. Represent.},
}

@article{imaging,
  year={2021},
  pages={406--416},
  number={4},
  volume={18},
  journal={Nat. Methods},
  author={Fang, Linjing and Monroe, Fred and Novak, Sammy Weiser and Kirk, Lyndsey and Schiavon, Cara R and Yu, Seungyoon B and Zhang, Tong and Wu, Melissa and Kastner, Kyle and Latif, Alaa Abdel and others},
  title={Deep learning-based point-scanning super-resolution imaging},
  doi={10.1038/s41592-021-01080-z},
}

@inproceedings{recognition,
  year={2017},
  pages={1222--1230},
  booktitle={Proc. IEEE Conf. Comput. Vis. Pattern Recog.},
  author={Li, Jianan and Liang, Xiaodan and Wei, Yunchao and Xu, Tingfa and Feng, Jiashi and Yan, Shuicheng},
  title={Perceptual generative adversarial networks for small object detection},
  doi={10.1109/cvpr.2017.211},
}

@article{micro,
  year={2021},
  pages={194--202},
  number={2},
  volume={18},
  journal={Nat. Methods},
  author={Qiao, Chang and Li, Di and Guo, Yuting and Liu, Chong and Jiang, Tao and Dai, Qionghai and Li, Dong},
  title={Evaluation and development of deep neural networks for image super-resolution in optical microscopy},
  doi={10.1038/s41592-020-01048-5},
}

@inproceedings{dis-reg,
  year={2018},
  author={Li, Jian and Tu, Zhaopeng and Yang, Baosong and Lyu, Michael R and Zhang, Tong},
  title={Multi-head attention with disagreement regularization},
  doi={10.18653/v1/D18-1317},
  booktitle={Proc. Conf. Empirical Methods Nat. Lang. Process.},
  pages={2897--2903},
}

@inproceedings{slim,
  year={2022},
  pages={432--448},
  booktitle={Proc. Eur. Conf. Comput. Vis.},
  author={Zong, Zhuofan and Li, Kunchang and Song, Guanglu and Wang, Yali and Qiao, Yu and Leng, Biao and Liu, Yu},
  title={Self-slimmed vision transformer},
  doi={10.1007/978-3-031-20083-0_26},
}

@inproceedings{PA,
  year={2020},
  pages={56--72},
  booktitle={Proc. Eur. Conf. Comput. Vis. Workshops},
  author={Zhao, Hengyuan and Kong, Xiangtao and He, Jingwen and Qiao, Yu and Dong, Chao},
  title={Efficient image super-resolution using pixel attention},
  doi={10.1007/978-3-030-67070-2_3},
}

@article{MSC,
  year={2020},
  journal={arXiv preprint arXiv:2008.00239},
  author={Feng, Ruicheng and Guan, Weipeng and Qiao, Yu and Dong, Chao},
  title={Exploring multi-scale feature propagation and communication for image super resolution},
  doi={10.48550/arXiv.2008.00239},
}

@article{DWC,
  pages={2521--2534},
  number={8},
  volume={29},
  year={2019},
  title={A Real-Time Convolutional Neural Network for Super-Resolution on {FPGA} With Applications to 4K {UHD} 60 fps Video Services},
  journal={IEEE Trans. Circuits Syst. Video Technol.},
  author={Kim, Yongwoo and Choi, Jae-Seok and Kim, Munchurl},
  doi={10.1109/tcsvt.2018.2864321},
}

@inproceedings{IMDN,
  year={2019},
  pages={2024--2032},
  booktitle={Proc. ACM Int. Conf. Multimedia},
  author={Hui, Zheng and Gao, Xinbo and Yang, Yunchu and Wang, Xiumei},
  title={Lightweight image super-resolution with information multi-distillation network},
  doi={10.1145/3343031.3351084},
}

@inproceedings{ShiftConv,
  year={2018},
  pages={9127--9135},
  booktitle={Proc. IEEE Conf. Comput. Vis. Pattern Recog.},
  author={Wu, Bichen and Wan, Alvin and Yue, Xiangyu and Jin, Peter and Zhao, Sicheng and Golmant, Noah and Gholaminejad, Amir and Gonzalez, Joseph and Keutzer, Kurt},
  title={Shift: A zero flop, zero parameter alternative to spatial convolutions},
  doi={10.1109/cvpr.2018.00951},
}

@inproceedings{attention,
  year={2017},
  booktitle={Proc. Adv. Neural Inform. Process. Syst.},
  author={Vaswani, Ashish and Shazeer, Noam and Parmar, Niki and Uszkoreit, Jakob and Jones, Llion and Gomez, Aidan N and Kaiser, {\L}ukasz and Polosukhin, Illia},
  title={Attention is all you need},
  doi={10.65215/ysbyhc05},
  volume={30},
  pages={5998--6008},
}

@inproceedings{NTIRE,
  year={2022},
  pages={1062--1102},
  booktitle={Proc. IEEE Conf. Comput. Vis. Pattern Recog. Workshops},
  author={Li, Yawei and Zhang, Kai and Timofte, Radu and Van Gool, Luc and Kong, Fangyuan and Li, Mingxi and Liu, Songwei and Du, Zongcai and Liu, Ding and Zhou, Chenhui and others},
  title={{NTIRE} 2022 challenge on efficient super-resolution: Methods and results},
  doi={10.1109/cvprw56347.2022.00118},
}

@inproceedings{PixelUnshuffle,
  year={2016},
  pages={1874--1883},
  booktitle={Proc. IEEE Conf. Comput. Vis. Pattern Recog.},
  author={Shi, Wenzhe and Caballero, Jose and Husz{\'a}r, Ferenc and Totz, Johannes and Aitken, Andrew P and Bishop, Rob and Rueckert, Daniel and Wang, Zehan},
  title={Real-time single image and video super-resolution using an efficient sub-pixel convolutional neural network},
  doi={10.1109/cvpr.2016.207},
}

@inproceedings{Restormer,
  year={2022},
  booktitle={Proc. IEEE Conf. Comput. Vis. Pattern Recog.},
  author={Zamir, Syed Waqas and Arora, Aditya and Khan, Salman and Hayat, Munawar and Khan, Fahad Shahbaz and Yang, Ming-Hsuan},
  title={Restormer: Efficient transformer for high-resolution image restoration},
  doi={10.1109/cvpr52688.2022.00564},
  pages={5728--5739},
}

@inproceedings{DLGSANet,
  pages={12792--12801},
  year={2023},
  booktitle={Proc. IEEE Int. Conf. Comput. Vis.},
  title={{DLGSANet}: Lightweight Dynamic Local and Global Self-Attention Network for Image Super-Resolution},
  author={Li, Xiang and Dong, Jiangxin and Tang, Jinhui and Pan, Jinshan},
  doi={10.1109/iccv51070.2023.01175},
}

@inproceedings{SAFMN,
  pages={13190--13199},
  year={2023},
  booktitle={Proc. IEEE Int. Conf. Comput. Vis.},
  title={Spatially-Adaptive Feature Modulation for Efficient Image Super-Resolution},
  author={Sun, Long and Dong, Jiangxin and Tang, Jinhui and Pan, Jinshan},
  doi={10.1109/iccv51070.2023.01213},
}

@inproceedings{SPIN,
  pages={12728--12737},
  year={2023},
  booktitle={Proc. IEEE Int. Conf. Comput. Vis.},
  title={Lightweight Image Super-Resolution with Superpixel Token Interaction},
  author={Zhang, Aiping and Ren, Wenqi and Liu, Yi and Cao, Xiaochun},
  doi={10.1109/iccv51070.2023.01169},
}

@inproceedings{DIPNet,
  pages={1692--1701},
  year={2023},
  booktitle={Proc. IEEE Conf. Comput. Vis. Pattern Recog. Workshops},
  title={{DIPNet}: Efficiency Distillation and Iterative Pruning for Image Super-Resolution},
  author={Yu, Lei and Li, Xinpeng and Li, Youwei and Jiang, Ting and Wu, Qi and Fan, Haoqiang and Liu, Shuaicheng},
  doi={10.1109/cvprw59228.2023.00170},
}

@inproceedings{NTIRE2023,
  pages={1922--1960},
  year={2023},
  title={{NTIRE} 2023 Challenge on Efficient Super-Resolution: Methods and Results},
  booktitle={Proc. IEEE Conf. Comput. Vis. Pattern Recog. Workshops},
  author={Li, Yawei and Zhang, Yulun and Timofte, Radu and Van Gool, Luc and Yu, Lei and others},
  doi={10.1109/cvprw59228.2023.00189},
}

@article{GELU,
  year={2016},
  journal={arXiv preprint arXiv:1606.08415},
  author={Hendrycks, Dan and Gimpel, Kevin},
  title={Gaussian error linear units ({GELUs})},
  doi={10.48550/arXiv.1606.08415},
}

@article{LN,
  year={2016},
  journal={arXiv preprint arXiv:1607.06450},
  author={Jimmy Lei Ba and Jamie Ryan Kiros and Geoffrey E. Hinton},
  title={Layer normalization},
  doi={10.48550/arXiv.1607.06450},
}

@inproceedings{EMSR,
  year={2025},
  pages={1431--1440},
  booktitle={Proc. IEEE Conf. Comput. Vis. Pattern Recog. Workshops},
  author={Chai, Xinning and Zhang, Yao and Zhang, Yuxuan and Cheng, Zhengxue and Qin, Yingsheng and Yang, Yucai and Song, Li},
  title={Distillation-Supervised Convolutional Low-Rank Adaptation for Efficient Image Super-Resolution},
  doi={10.1109/cvprw67362.2025.00132},
}

@inproceedings{LightBSR,
  year={2025},
  pages={11927--11936},
  booktitle={Proc. IEEE Int. Conf. Comput. Vis.},
  author={Yuan, Jiang and Ma, Ji and Wang, Bo and Ke, Guanzhou and Hu, Weiming},
  title={{LightBSR}: Towards Lightweight Blind Super-Resolution via Discriminative Implicit Degradation Representation Learning},
  doi={10.1109/iccv51701.2025.01109},
}

@inproceedings{AutoLUT,
  year={2025},
  pages={23131--23140},
  booktitle={Proc. IEEE Conf. Comput. Vis. Pattern Recog.},
  author={Xu, Yuheng and Yang, Shijie and Liu, Xin and Liu, Jie and Tang, Jie and Wu, Gangshan},
  title={{AutoLUT}: {LUT}-Based Image Super-Resolution with Automatic Sampling and Adaptive Residual Learning},
  doi={10.1109/cvpr52734.2025.02154},
}

@inproceedings{PiSA-SR,
  year={2025},
  pages={2333--2343},
  booktitle={Proc. IEEE Conf. Comput. Vis. Pattern Recog.},
  author={Sun, Lingchen and Wu, Rongyuan and Ma, Zhiyuan and Liu, Shuaizheng and Yi, Qiaosi and Zhang, Lei},
  title={Pixel-level and semantic-level adjustable super-resolution: A dual-{LoRA} approach},
  doi={10.1109/cvpr52734.2025.00223},
}

@inproceedings{AdcSR,
  year={2025},
  pages={28208--28220},
  booktitle={Proc. IEEE Conf. Comput. Vis. Pattern Recog.},
  author={Chen, Bin and Li, Gehui and Wu, Rongyuan and Zhang, Xindong and Chen, Jie and Zhang, Jian and Zhang, Lei},
  title={Adversarial diffusion compression for real-world image super-resolution},
  doi={10.1109/cvpr52734.2025.02627},
}

@inproceedings{SparseViT,
  year={2025},
  pages={7024--7032},
  number={7},
  volume={39},
  booktitle={Proc. AAAI Conf. Artif. Intell.},
  author={Su, Lei and Ma, Xiaochen and Zhu, Xuekang and Niu, Chaoqun and Lei, Zeyu and Zhou, Ji-Zhe},
  title={Can we get rid of handcrafted feature extractors? {SparseViT}: Nonsemantics-centered, parameter-efficient image manipulation localization through spare-coding transformer},
  doi={10.1609/aaai.v39i7.32754},
}

@inproceedings{SFHformer,
  year={2024},
  pages={381--402},
  booktitle={Proc. Eur. Conf. Comput. Vis.},
  author={Jiang, Xingyu and Zhang, Xiuhui and Gao, Ning and Deng, Yue},
  title={When fast fourier transform meets transformer for image restoration},
  doi={10.1007/978-3-031-72995-9_22},
}

@article{TransMamba,
  year={2024},
  journal={arXiv preprint arXiv:2409.00410},
  author={Sun, Shangquan and Ren, Wenqi and Zhou, Juxiang and Gan, Jianhou and Wang, Rui and Cao, Xiaochun},
  title={A hybrid transformer-mamba network for single image deraining},
  doi={10.48550/arXiv.2409.00410},
}

@inproceedings{DPDD,
  year={2020},
  pages={111--126},
  booktitle={Proc. Eur. Conf. Comput. Vis.},
  author={Abuolaim, Abdullah and Brown, Michael S},
  title={Defocus deblurring using dual-pixel data},
  doi={10.1007/978-3-030-58607-2_7},
}

@inproceedings{diffDeblur,
  doi={10.1109/ICASSP49660.2025.10889855},
  title={Efficient Defocus Deblurring Networks Based on Diffusion Models},
  author={Chen, Kang and Liu, Yuanjie},
  year={2025},
  booktitle={Proc. IEEE Int. Conf. Acoust., Speech Signal Process.},
  pages={1--5},
}

@article{he1,
  year={2025},
  journal={IEEE Trans. Pattern Anal. Mach. Intell.},
  author={He, Chunming and Shen, Yuqi and Fang, Chengyu and Xiao, Fengyang and Tang, Longxiang and Zhang, Yulun and Zuo, Wangmeng and Guo, Zhenhua and Li, Xiu},
  title={Diffusion Models in Low-Level Vision: A Survey},
  doi={10.1109/tpami.2025.3545047},
  volume={47},
  number={6},
  pages={4630--4651},
}

@article{he2,
  year={2025},
  journal={IEEE Trans. Pattern Anal. Mach. Intell.},
  author={He, Chunming and Li, Kai and Zhang, Yachao and Yang, Ziyun and Pang, Youwei and Tang, Longxiang and Fang, Chengyu and Zhang, Yulun and Kong, Linghe and Li, Xiu and Farsiu, Sina},
  title={Segment Concealed Objects With Incomplete Supervision},
  doi={10.1109/tpami.2025.3576209},
  volume={47},
  number={9},
  pages={7832--7851},
}

@article{gong1,
  year={2021},
  journal={arXiv preprint arXiv:2101.08533},
  author={Gong, Yunpeng and Huang, Liqing and Chen, Lifei},
  title={Eliminate deviation with deviation for data augmentation and a general multi-modal data learning method},
  doi={10.48550/arXiv.2101.08533},
}

@inproceedings{gong2,
  year={2022},
  pages={4313--4322},
  booktitle={Proc. IEEE Conf. Comput. Vis. Pattern Recog. Workshops},
  author={Gong, Yunpeng and Huang, Liqing and Chen, Lifei},
  title={Person re-identification method based on color attack and joint defence},
  doi={10.1109/cvprw56347.2022.00477},
}

@article{chen2,
  pages={4784--4800},
  number={5},
  volume={35},
  year={2025},
  title={Underwater Image Restoration Through a Prior Guided Hybrid Sense Approach and Extensive Benchmark Analysis},
  journal={IEEE Trans. Circuits Syst. Video Technol.},
  author={Guo, Xiaojiao and Chen, Xuhang and Wang, Shuqiang and Pun, Chi-Man},
  doi={10.1109/tcsvt.2025.3525593},
}

@inproceedings{gao1,
  year={2024},
  volume={37},
  title={Stabilizing Zero-Shot Prediction: A Novel Antidote to Forgetting in Continual Vision-Language Tasks},
  booktitle={Proc. Adv. Neural Inform. Process. Syst.},
  author={Gao, Zijian and Zhang, Xingxing and Xu, Kele and Mao, Xinjun and Wang, Huaimin},
  doi={10.52202/079017-4080},
  pages={128462--128488},
}

@article{gao2,
  pages={16763--16771},
  year={2025},
  author={Gao, Zijian and Han, Shanhao and Zhang, Xingxing and Xu, Kele and Zhou, Dulan and Mao, Xinjun and Dou, Yong and Wang, Huaimin},
  journal={Proc. AAAI Conf. Artif. Intell.},
  number={16},
  volume={39},
  title={Maintaining Fairness in Logit-based Knowledge Distillation for Class-Incremental Learning},
  doi={10.1609/aaai.v39i16.33842},
}

@article{zhang1,
  year={2025},
  pages={6590--6610},
  number={9},
  volume={133},
  journal={Int. J. Comput. Vis.},
  author={Zhang, Yingkai and Lai, Zeqiang and Zhang, Tao and Fu, Ying and Zhou, Chenghu},
  title={Unaligned {RGB} Guided Hyperspectral Image Super-Resolution with Spatial-Spectral Concordance},
  doi={10.1007/s11263-025-02466-8},
}

@article{FCDFusion,
  year={2025},
  pages={195--211},
  number={1},
  volume={11},
  journal={Comput. Vis. Media},
  author={Hesong Li and Ying Fu},
  title={{FCDFusion}: A fast, low color deviation method for fusing visible and infrared image pairs},
  doi={10.26599/cvm.2025.9450330},
}

@inproceedings{SFIN,
  pages={21287--21296},
  year={2025},
  month={June},
  booktitle={Proc. IEEE Conf. Comput. Vis. Pattern Recog.},
  title={Noise Calibration and Spatial-Frequency Interactive Network for {STEM} Image Enhancement},
  author={Li, Hesong and Wu, Ziqi and Shao, Ruiwen and Zhang, Tao and Fu, Ying},
  doi={10.1109/cvpr52734.2025.01983},
}

@article{Trim-SOD,
  year={2025},
  volume={5},
  journal={Space: Sci. Technol.},
  author={Tianyu Zhu and Hesong Li and Ying Fu},
  title={{TriM-SOD}: A Multi-modal, Multi-task, and Multi-scale Spacecraft Optical Dataset},
  doi={10.34133/space.0299},
  note={Art. no. 0299},
}

@article{SFFN,
  title={Spatial-Frequency Learning for Scanning Transmission Electron Microscopy Image Enhancement},
  author={Li, Hesong and Fu, Ying and Wu, Ziqi and Shao, Ruiwen and Zhang, Tao},
  journal={IEEE Trans. Pattern Anal. Mach. Intell.},
  pages={1--17},
  year={2026},
  doi={10.1109/TPAMI.2026.3740932},
  note={{Early Access}},
}

@article{BinRVR,
  title={Binarized High-Efficiency {RAW} Video Restoration and Beyond},
  author={Zhu, Tianyu and Fu, Ying and Li, Hesong and Zhang, Gengchen and Yuan, Xin and Zhang, Yulun},
  journal={IEEE Trans. Pattern Anal. Mach. Intell.},
  pages={1--18},
  year={2026},
  doi={10.1109/TPAMI.2026.3725551},
  note={{Early Access}},
}


\begin{IEEEbiography}[{\includegraphics[width=1in,height=1.25in,clip,keepaspectratio]{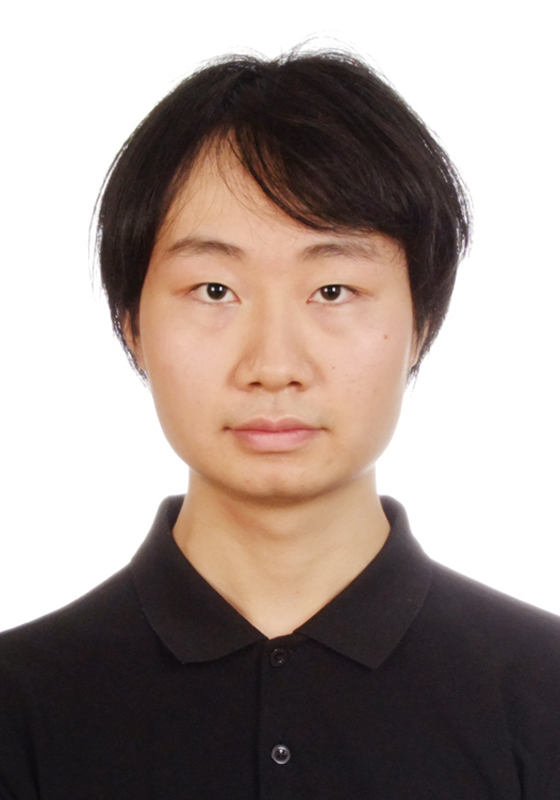}}]{Hesong Li}
received a B.S. degree in mathematics and applied mathematics from Dalian Maritime University, Dalian, China, in 2021. He is currently a Ph.D. candidate at the School of Computer Science and Technology, Beijing Institute of Technology, Beijing, China. His research interests include artificial intelligence and image processing.
\end{IEEEbiography}

\begin{IEEEbiography}[{\includegraphics[width=1in,height=1.25in,clip,keepaspectratio]{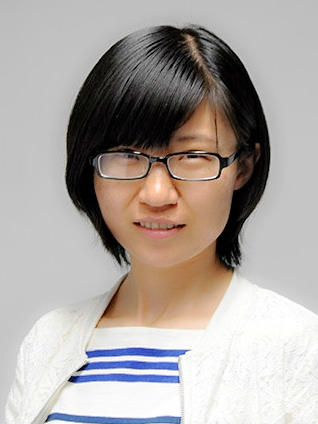}}]{Ying Fu}
received a B.S. degree in electronic engineering from Xidian University, Xi'an, China, in 2009, an M.S. degree in automation from Tsinghua University, Beijing, China, in 2012, and a Ph.D. degree in information science and technology from the University of Tokyo, Japan, in 2015. She is currently a Professor at the School of Computer Science and Technology, Beijing Institute of Technology. Her research interests include computer vision, image and video processing, and computational photography. 
\end{IEEEbiography}

\begin{IEEEbiography}[{\includegraphics[width=1in,height=1.25in,clip,keepaspectratio]{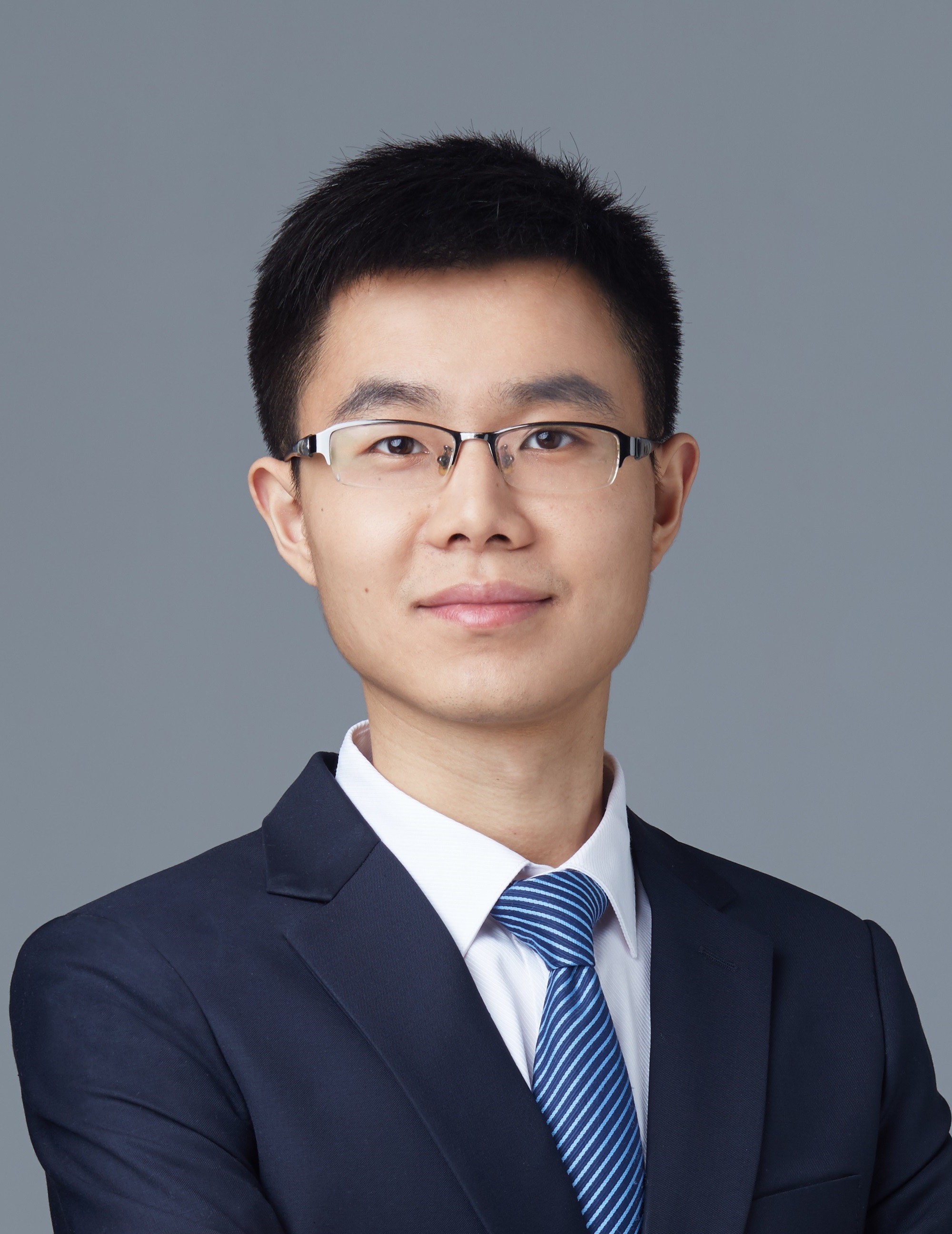}}]{Debing Zhang}
received a B.S. degree in math and applied mathematics from Zhejiang University, China, in 2010, and a Ph.D. degree in computer science at Zhejiang University, China, in 2015. He is currently the leader of LLM research and application at Xiaohongshu. His research interests include machine learning, computer vision, data mining, and large language and multimodal models.
\end{IEEEbiography}

\begin{IEEEbiography}[{\includegraphics[width=1in,height=1.25in,clip,keepaspectratio]{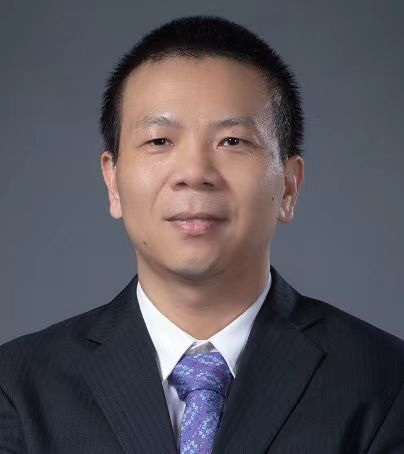}}]{Xin Yuan} (SM'16) received the BEng and MEng degrees from Xidian University, in 2007 and 2009, respectively, and the PhD from the Hong Kong Polytechnic University, in 2012. 
He is currently an Associate Professor at Westlake University.  He was a video analysis and coding lead researcher at Bell Labs, Murray Hill, NJ, USA from 2015 to 2021. Prior to this, he was a Post-Doctoral Associate in the Department of Electrical and Computer Engineering, Duke University from 2012 to 2015.
His research interests are 
computational imaging and machine learning. 
He has been the Associate Editor of {\em Pattern Recognition} (2019-), {\em International Journal of Pattern Recognition and Artificial Intelligence} (2020-) and {\em Chinese Optics Letters} (2021-). He led the special issue of "Deep Learning for High Dimensional Sensing" in the {\em IEEE Journal of Selected Topics in Signal Processing} in 2022.
\end{IEEEbiography}

\begin{IEEEbiography}[{\includegraphics[width=1in,height=1.25in,clip,keepaspectratio]{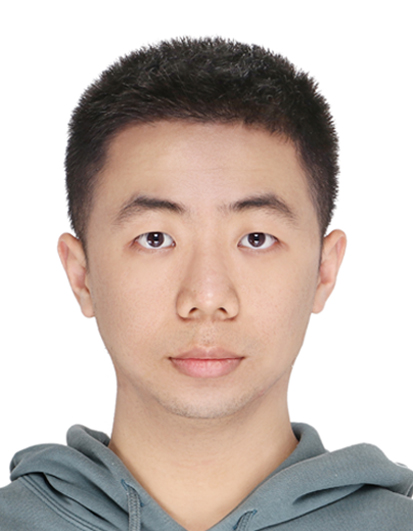}}]{Yong Guo} received a Ph.D. degree from the School from South China University of Technology in 2021. He is currently a post-doctoral researcher at the Computer Vision and Machine Learning Group in Max Planck Institute for Informatics (MPI-INF), supervised by Prof. Bernt Schiele. His research interests include model compression and image restoration.
\end{IEEEbiography}

\begin{IEEEbiography}[{\includegraphics[width=1in,height=1.25in,clip,keepaspectratio]{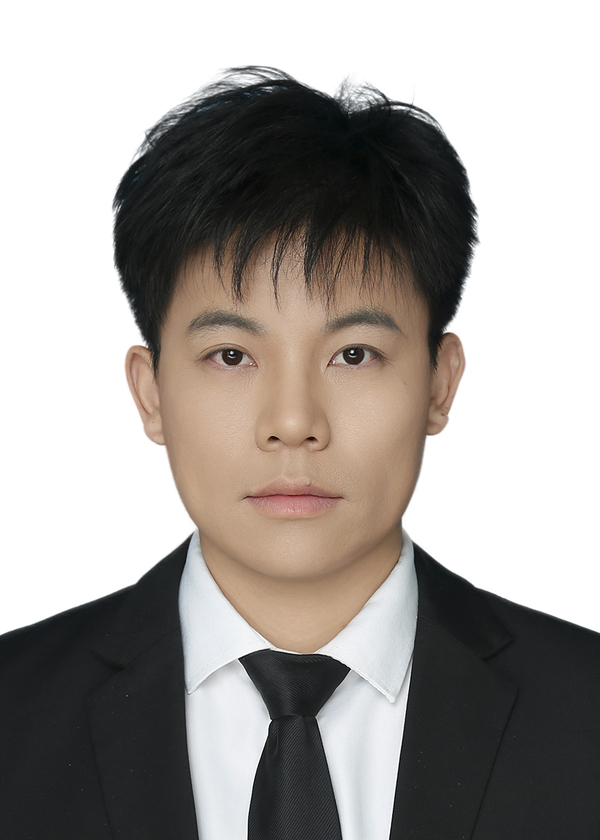}}]{Yulun Zhang} received a B.E. degree from the School of Electronic Engineering, Xidian University, China, in 2013, an M.E. degree from the Department of Automation, Tsinghua University, China, in 2017, and a Ph.D. degree from the Department of ECE, Northeastern University, USA, in 2021. He is currently an associate professor at Shanghai Jiao Tong University, Shanghai, China. He was a postdoctoral researcher at Computer Vision Lab, ETH Zürich, Switzerland. He also worked as a research fellow at Harvard University, USA. His research interests include image/video restoration and synthesis, biomedical image analysis, model compression, multimodal computing, large language model, and computational imaging. He is/was an Area Chair for CVPR, ICCV, ECCV, NeurIPS, ICML, ICLR, IJCAI, ACM MM, and a Senior Program Committee (SPC) member for IJCAI and AAAI.
\end{IEEEbiography}


\vfill

\end{document}